\documentclass[11pt]{article}

\usepackage[final]{acl}
\usepackage{times}
\usepackage{latexsym}
\usepackage[T1]{fontenc}
\usepackage[utf8]{inputenc}
\usepackage{microtype}
\usepackage{inconsolata}
\usepackage{graphicx}
\usepackage{booktabs}
\usepackage{multirow}
\usepackage{amsmath,amssymb,amsthm}
\usepackage{xcolor}
\usepackage{tabularx}
\usepackage{rotating}
\usepackage{placeins}

\newtheorem{proposition}{Proposition}

\newcommand{\resp}[1]{\texttt{<<#1>>}}

\title{What Is in a Likelihood?\\Format, Confidence and Knowledge in Models of Human Behaviour}

\author{
  Yuqi Wu$^{1}$\thanks{Corresponding author.},
  Jie Chen$^{1}$\footnotemark[1] \\
  $^1$College of Biomedical Engineering, Fudan University \\
  \texttt{\{ywu\_hb,chen\_j\}@fudan.edu.cn} \\
  \footnotetext[1]{Corresponding authors.}
}

\begin{document}
\maketitle

\begin{abstract}
Models of human behaviour, from cognitive models to human-trained language models, are primarily evaluated by the likelihood they assign to real human responses. In this study, we show that for language models this likelihood mixes three things: whether the model expects a valid answer (format), how sure it is (confidence), and what it knows about the person (knowledge). An exact decomposition with cross-validated calibration separates them. Which part dominates depends on how much of a person the model has seen: on a first response, format is half of the likelihood. Given a long record of a person, a base model with no behavioural training predicts people better than the expert cognitive model in 28 of 33 domains (70B: 30). Post-training makes models over-confident about people rather than ignorant of them: the raw likelihood understates all six post-trained models we score, and one chat model's wins over the cognitive models rise from 8 to 21. On 188 unseen experiments, behavioural training mostly teaches the answer format, and beneath it a prior that pretraining lacks: how strongly people repeat rewarded choices (10--23\% of the human effect for open models up to 70B, 64--75\% for behaviour-trained ones). We released our code and protocol\footnote{\url{https://anonymous.4open.science/r/NLL_Decomposition-E2E1/}}.
\end{abstract} 

%=====================================================================
\section{Introduction}

A unified theory of human cognition should predict what people do in any task \citep{newell1990unified,anderson2004integrated}, and its central test is the likelihood it assigns to the responses people actually gave. Cognitive models are fitted and compared by this likelihood \citep{daw2011model,wilson2019ten}, and language models are now tested against people across the behavioural sciences, from reading times \citep{liu2024temperature} to opinions \citep{argyle2023out,santurkar2023whose} and classic experiments \citep{binz2023using}. The strongest recent claims rest on likelihood: a language model trained on 160 experiments predicts held-out people better than the expert cognitive model of each domain \citep{binz2025centaur}, and post-training lowers the likelihood of human responses \citep{yuan2026human,binz2026posttraining}.

\begin{figure*}[!t]
  \centering
  \includegraphics[width=\textwidth]{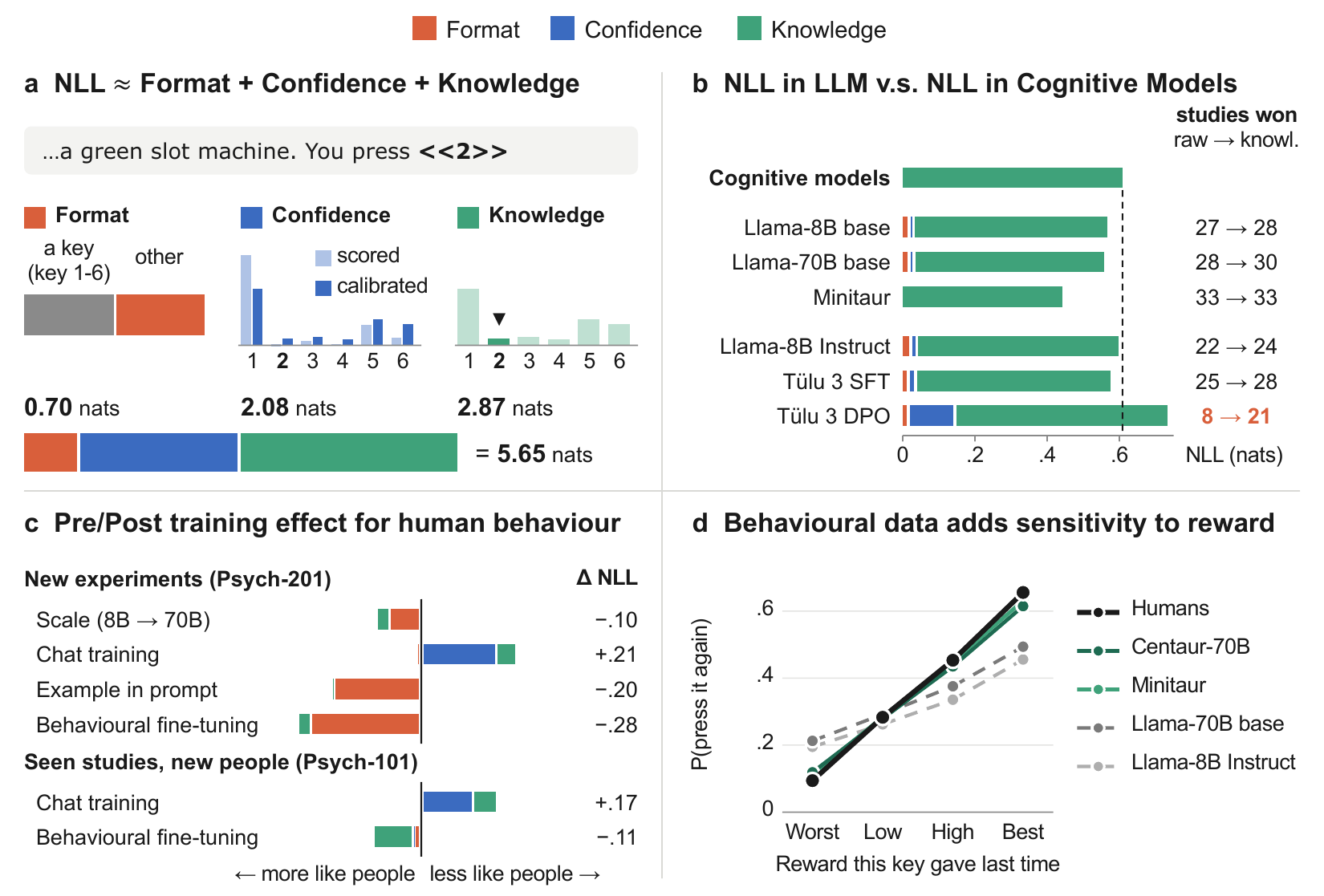}
  \caption{\textbf{What is in a likelihood?} (a) One response, the first key press of a held-out Bandit City participant \citep{jagadish2023zero} scored by T\"ulu~3 DPO, split by Proposition~\ref{prop:decomp}. (b) Psych-101, 33  studies: mean NLL per response by part; dashed line: cognitive models; right: studies in which the model beats the  cognitive model, raw $\to$ knowledge. (c) Change in NLL from a reference model, by part (scale: 70B vs.\ 8B base; chat:  T\"ulu~3 DPO vs.\ base; example: one example transcript in the prompt; behavioural fine-tuning: Minitaur vs.\ base).  (d) Bandit City: probability of pressing the same key again by the reward it gave last time, after calibration.}
  \label{fig:teaser}
\end{figure*}

Yet a model can assign people's choices a low likelihood and still know them well. In Figure~\ref{fig:teaser}a a chat model loses 5.65 nats on a participant's first key press, but only half of that reflects what it believes about the person: it puts half of its probability on text that is not a key, and among the keys it is far too sure of the wrong one. A cognitive model can do neither, since it outputs only valid options and fits its decision noise, so its likelihood measures knowledge alone. A language model's likelihood mixes format, confidence and knowledge, and which dominates depends on how much of the person the model has seen. In everyday use, as a simulated participant or survey respondent, it sees little, and there format is the largest part: 49--59\% of the likelihood on a person's first response, 27--35\% over the first five.

We separate the three parts exactly (Proposition~\ref{prop:decomp}), with calibration cross-validated over people, for fifteen open models from 7B to 70B on three views of human behaviour: held-out participants of 33 Psych-101 domains with expert cognitive models, 188 Psych-201 experiments that no model has seen, and the opinions of the U.S. population on 1,494 survey questions.

\paragraph{Pretraining already contains a strong model of human behaviour.} Given a long record of a person (Psych-101: a median of 65 responses), a base model's likelihood is almost entirely knowledge, and with no behavioural training an 8B base model predicts people better than the expert cognitive model in 28 of 33 domains, a 70B base model in 30 (Figure~\ref{fig:teaser}b). Minitaur, the 8B Centaur, wins all 33, and a third of its lead is already in its base.

\paragraph{Post-training makes models over-confident about people, not ignorant of them.} All six post-trained models we score are more over-confident than their base, so the raw likelihood understates every one: T\"ulu~3 DPO beats the cognitive model in 8 domains raw and in 21 once calibrated. The over-confidence enters with preference optimisation, not supervised fine-tuning, and on unseen experiments it is 68--89\% of what chat training costs.

\paragraph{Training on behaviour teaches the answer format, and a prior that text lacks.} On unseen experiments, 67--76\% of the gain from behavioural fine-tuning is the format of the first response, which one example transcript in the prompt largely supplies (Figure~\ref{fig:teaser}c). Beneath it lies sensitivity to reward: open models up to 70B capture 10--23\% of how strongly people repeat a rewarded choice, the Centaur models 64--75\% (Figure~\ref{fig:teaser}d).

Our contributions are an exact, cross-validated decomposition of the likelihood of human responses with a reporting protocol; a knowledge-to-knowledge comparison of language models with expert cognitive models; and an account of what post-training, behavioural fine-tuning, prompting and scale each change, including one identified piece of human knowledge that pretraining lacks.

\section{Related work}
\label{sec:related}

\paragraph{Predicting human behaviour.} Computational cognitive models are fitted and compared by how well they predict people's choices \citep{daw2011model,wilson2019ten}, and models trained on large datasets of human decisions can predict them better than classic theories \citep{bourgin2019cognitive,peterson2021using}. Language models carry this approach to behaviour described in natural language: they reproduce classic experiments \citep{aher2023using}, stand in for survey respondents \citep{argyle2023out,santurkar2023whose}, and, trained on transcripts of many experiments, predict people across domains \citep{binz2025centaur}. In psycholinguistics, their surprisal is compared with human reading times, and better language models can fit reading times worse \citep{oh2023surprisal}. We ask what the likelihood behind such comparisons measures.

\paragraph{Calibration.} Preference optimisation makes models over-confident \citep{kadavath2022language,tian2023just}. Temperature scaling improves the fit of language models to reading times \citep{liu2024temperature} and to opinion distributions \citep{meister2025benchmarking}, and option biases are known from multiple-choice evaluation \citep{zhao2021calibrate}. Proper scores split into calibration and refinement \citep{brocker2009reliability,kull2015novel}; our knowledge term is the refinement part, evaluated on new people.

%=====================================================================
\section{Method: what is in a likelihood}
\label{sec:decomp}

Most behavioural experiments ask people to pick one of a known set of options: a key, a gamble or an answer letter. For a response $y$ from a choice set $C$, let $p$ be the model's next-token distribution, $p(C)=\sum_{c\in C}p(c)$, $q_1$ the renormalisation of $p$ over $C$, $q_\tau$ the same with logits divided by a temperature $\tau$, and $q_{\tau,b}$ the same with a bias $b_c$ per option.

\begin{proposition}[Decomposition]
\label{prop:decomp}
For any $\tau>0$ and biases $b$,
\begin{align*}
-\log p(y) \;=\; &\underbrace{-\log p(C)}_{\text{format}}\\
&\;+\;\underbrace{\big[\log q_\tau(y)-\log q_1(y)\big]}_{\text{temperature}}\\
&+\;\underbrace{\big[\log q_{\tau,b}(y)-\log q_\tau(y)\big]}_{\text{option bias}}\\
&\;\underbrace{-\log q_{\tau,b}(y)}_{\text{knowledge}}
\end{align*}
\end{proposition}

\paragraph{Calibration on other people.} The parts are defined by how $\tau$ and $b$ are chosen. We fit them per experiment on half of the participants and evaluate on the other half (2-fold cross-validation over participants), so the confidence terms, temperature and option bias, remove only miscalibration that generalises to new people, and the knowledge term is an out-of-sample NLL of a calibrated model. A stricter variant fits one temperature per model on all other experiments or studies, using no data from the target.

\paragraph{What knowledge measures.} Averaged over people's responses $y\sim h$, knowledge is $H(h)+D_{\mathrm{KL}}(h\,\|\,q_{\tau,b})$. The entropy of people's choices is the same for any two models scored on the same responses, so a difference in knowledge is a difference in how far the calibrated model is from people: the refinement part of a proper score, with format and confidence as its calibration parts \citep{brocker2009reliability,kull2015novel}. Top-1 accuracy on the choice set, which no temperature changes, orders all our comparisons as knowledge does (Appendix~\ref{app:checks}).

\paragraph{A cognitive model's likelihood is knowledge.} A cognitive model assigns probability only to valid options, so its format term is zero, and its softmax temperature is fitted, so its confidence term is near zero on new participants of the same task. Its likelihood is therefore knowledge, and it compares directly with a language model's knowledge term.

\paragraph{Choice sets.} In Psych-201 the choice set is fixed per experiment. In Psych-101 key letters vary between people, so a participant's set is the responses they gave that are also named in their instructions; this uses which keys exist, not how often each was pressed, leaves the total NLL unchanged, and covers 33 of the 37 studies (the others ask for free numbers or have a single key); with letters that differ between people, confidence is a temperature only. For Psych-201 experiments with free numbers or text we fit one temperature on the full vocabulary and report each
participant's first response separately.

\begin{figure*}[!t]
  \centering
  \includegraphics[width=\textwidth]{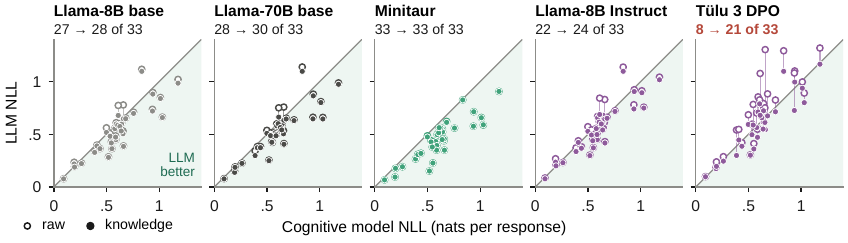}
  \caption{Psych-101, 33 studies: NLL of the cognitive model ($x$) and of a language model ($y$), raw (hollow)
  and knowledge (filled). Below the diagonal the language model is better; titles count such studies, raw $\to$
  knowledge.}
  \label{fig:cog}
\end{figure*}

%=====================================================================
\section{Experiments and results}
\label{sec:results}

\subsection{Setup}
\label{sec:setup}

\paragraph{Human behaviour.} Psych-101 \citep{binz2025centaur} and Psych-201 \citep{binz2026posttraining,psych201} are the two largest collections of human behaviour in natural language, spanning decision making, reinforcement learning, memory, categorisation and planning; each participant's trials form one transcript with responses enclosed in \resp{$\cdot$}. \emph{Psych-101}: held-out participants of the 37 studies with a published cognitive model (6,050 transcripts, 992,867 responses, up to 32,768 tokens), new to Centaur although their experiments are not. \emph{Psych-201}: 188 experiments from 103 studies that no model has seen, with up to 30 participants each (1.70M responses). We score the first 4,096 tokens of each transcript (569,683 responses) and rescore the rest at 32,768 tokens in Appendix~\ref{app:longctx}; in 44 experiments the first token of a response identifies one option of a fixed set. \emph{Opinions}: all 1,494 OpinionQA questions from 15 waves of the Pew American Trends Panel \citep{santurkar2023whose}, with the original zero-shot prompt; the model's distribution over the answer letters is compared with the survey-weighted U.S. distribution.

\paragraph{Models.} The cognitive models of \citet{binz2025centaur}, with their released NLLs on held-out participants. Fifteen open language models: Llama-3.1-8B base and Instruct \citep{grattafiori2024llama3}; T\"ulu~3 SFT, DPO and RLVR from the same base \citep{lambert2024tulu3}; Minitaur \citep{binz2025centaur}; OLMo-2, Qwen2.5 and Qwen3 base and post-trained \citep{olmo2024olmo2,qwen2024qwen25,yang2025qwen3}; and at 70B Llama-3.1 base and Instruct and Centaur-70B, the released LoRA adapter on the same base. The 70B models run in 4 bits \citep{dettmers2023qlora}, the others in bfloat16. On Psych-101 we score the Llama, T\"ulu and Qwen models and Llama-70B base.

\paragraph{Score.} We score each transcript as plain text and take the NLL of the tokens inside \resp{$\cdot$}, the standard score for these data, so that our numbers are directly comparable with published ones (Appendix~\ref{app:p101}). Scores are averaged over the responses of a study (Psych-101) or within experiments and then over experiments (Psych-201); on OpinionQA, the expected NLL of a respondent's answer is averaged within waves and then over waves. Intervals are 95\% bootstraps over participants, or over experiments (``exp''); resampling the 103 Psych-201 studies instead changes no conclusion.

\begin{table*}[!t]
\centering\small
\begin{tabular}{l rrrr rrr}
\toprule
& \multicolumn{4}{c}{All 188 experiments (full vocabulary)} & \multicolumn{3}{c}{44 choice experiments, responses 2+}\\
\cmidrule(lr){2-5}\cmidrule(lr){6-8}
Comparison & raw & first resp. & cal., 2+ & better & total & confidence & knowledge \\
\midrule
\multicolumn{8}{l}{\emph{Chat training (post-trained vs.\ base)}}\\
Llama-3.1-8B Instruct & +.130 & +.039 & +.085 & 3 / 8\% & +.039 & +.011 & +.026 \\
T\"ulu~3 SFT          & +.025 & $-$.017 & +.030 & 31 / 25\% & +.008 & +.007 & +.001 \\
T\"ulu~3 DPO          & +.475 & +.030 & +.220 & 3 / 2\% & +.228 & +.177 & +.050 \\
T\"ulu~3 RLVR         & +.503 & +.020 & +.229 & 3 / 2\% & +.238 & +.187 & +.050 \\
OLMo-2 DPO            & +.624 & +.040 & +.335 & 3 / 3\% & +.347 & +.234 & +.114 \\
Qwen2.5 Instruct      & +.286 & +.010 & +.133 & 5 / 3\% & +.104 & +.084 & +.020 \\
Qwen3 post-trained    & +.154 & $-$.017 & .000 & 30 / 46\% & +.036 & +.036 & +.004 \\
Llama-3.1-70B Instruct$^\dagger$ & $-$.026 & $-$.050 & +.019 & 56 / 19\% & +.040 & +.019 & +.018 \\
\midrule
\multicolumn{8}{l}{\emph{Behavioural fine-tuning, prompting and scale}}\\
Minitaur vs.\ Llama-8B           & $-$.157 & $-$.119 & $-$.040 & 90 / 80\% & $-$.034 & $-$.003 & $-$.032 \\
Centaur-70B vs.\ Llama-70B       & $-$.179 & $-$.120 & $-$.063 & 95 / 87\% & $-$.035 & $-$.003 & $-$.032 \\
Llama-8B + example vs.\ Llama-8B & $-$.113 & $-$.107 & $-$.007 & 95 / 71\% & $-$.009 & $-$.003 & $-$.005 \\
Minitaur vs.\ Llama-8B, both + example & $-$.052 & $-$.024 & $-$.030 & 77 / 74\% & $-$.025 & .000 & $-$.026 \\
Llama-70B vs.\ Llama-8B (scale)  & $-$.088 & $-$.021 & $-$.072 & 77 / 88\% & $-$.035 & $-$.001 & $-$.032 \\
\bottomrule
\end{tabular}
\caption{Psych-201: NLL differences from the reference model (nats per response; negative = more human-like).
First resp.: part of the raw difference from each participant's first response. Cal., 2+: after one cross-validated
temperature per experiment, without first responses. Better: share of experiments with lower NLL, raw / cal., 2+. Total
= format ($\leq$.004) + confidence + knowledge. Example rows use the 483,605 responses that fit the longer context.
$^\dagger$16-experiment pilot.}
  \label{tab:pairs}
\end{table*}

%---------------------------------------------------------------------
\subsection{Pretraining already contains a strong model of human behaviour}
\label{sec:cog}

\begin{table}[!t]
\centering\small
\setlength{\tabcolsep}{3pt}
\begin{tabular}{l rrrr c}
\toprule
Model & raw & format & conf. & knowl. & better \\
\midrule
Cognitive models & .608 & 0 & --- & .608 & \\
Llama-8B base & .549 & .013 & .004 & .532 & 27 / 28 \\
Llama-70B base & .541 & .013 & .005 & .522 & 28 / 30 \\
Minitaur (8B) & .444 & .001 & .000 & .442 & 33 / 33 \\
\addlinespace
Llama-8B Instruct & .580 & .018 & .008 & .554 & 22 / 24 \\
T\"ulu~3 SFT (8B) & .560 & .012 & .011 & .537 & 25 / 28 \\
T\"ulu~3 DPO (8B) & .718 & .012 & .119 & .586 & 8 / 21 \\
T\"ulu~3 RLVR (8B) & .724 & .011 & .125 & .589 & 7 / 21 \\
\addlinespace
Qwen2.5-7B base & .559 & .014 & .006 & .539 & 27 / 28 \\
Qwen2.5-7B Instruct & .617 & .005 & .047 & .566 & 19 / 23 \\
Qwen3-8B base & .621 & .022 & .020 & .579 & 18 / 22 \\
Qwen3-8B post-trained & .604 & .013 & .035 & .555 & 18 / 25 \\
\bottomrule
\end{tabular}
\caption{Psych-101, 33 studies: mean NLL per response and its parts (nats). Better: studies in which the model's NLL is below the cognitive model's, raw / knowledge.}
  \label{tab:cog}
\end{table}

Figure~\ref{fig:cog} and Table~\ref{tab:cog} compare each language model with the expert cognitive model of each domain. With no behavioural training, the 8B base model predicts people better in 28 of 33 domains on knowledge, the 70B base model in 30. The cognitive model keeps tasks whose structure must be inferred from few trials: odd-one-out similarity judgements, cue-based inference, a two-step task, a four-context bandit and one-shot choices between described lotteries at 8B, and at 70B the first two of these and one reinforcement-learning study. Where the language model wins, it often wins clearly: the 8B base model is better by more than .1 nats in 12 domains, most in a multi-task reinforcement-learning study (.37) and digit span (.22), and scale adds .010 nats of knowledge on average.

\paragraph{With a long record, likelihood is knowledge.} Format and confidence are 3\% of the 8B and 70B base models' NLL and 4\% of Qwen2.5's (Qwen3: 7\%), and zero for Minitaur. With a median of 65 earlier responses, the transcript shows what a valid answer is (the first response is 0.6\% of all responses); this is the long-record end of the curve in \S\ref{sec:format}. Format stays visible only where each person answers few or one-shot questions (8B base: .099 for intertemporal choices, .061 for described lotteries, at most .035 elsewhere).

\paragraph{Centaur's lead is knowledge.} Minitaur wins all 33 domains by .164 nats, all of it knowledge, and a third (.059) is already in its base. With one temperature per model fitted on the other studies instead, so that no data from the target study is used, the counts barely move (T\"ulu DPO 19, Minitaur 33, 8B base 27, 70B base 30; Appendix~\ref{app:p101}).

%---------------------------------------------------------------------
\subsection{Post-training makes models over-confident about people}
\label{sec:post}

\begin{figure*}[!t]
  \centering
  \includegraphics[width=\textwidth]{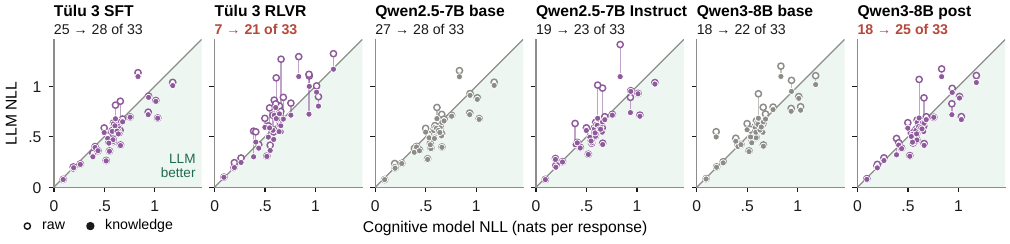}
  \caption{As Figure~\ref{fig:cog}, for the other post-trained and Qwen models.}
  \label{fig:cogpost}
\end{figure*}

\begin{table*}[!t]
\centering\footnotesize
\setlength{\tabcolsep}{2.5pt}
\begin{tabular}{l rrrr r}
\toprule
Comparison & total & format & temp. & knowl. & Rep. \\
\midrule
Llama-3.1-8B Instruct & +.411 & $-$.054 & +.477 & $-$.007 & $-$.055 $\to$ +.007 \\
T\"ulu~3 SFT & +.254 & +.051 & +.200 & $-$.002 & $-$.029 $\to$ +.002 \\
T\"ulu~3 DPO & +.670 & $-$.013 & +.685 & $-$.002 & $-$.081 $\to$ +.001 \\
T\"ulu~3 RLVR & +.763 & +.006 & +.757 & $-$.004 & $-$.083 $\to$ +.003 \\
OLMo-2 DPO & +.075 & $-$.115 & +.209 & $-$.015 & $-$.024 $\to$ +.011 \\
Qwen2.5 Instruct & +1.407 & +.044 & +1.375 & $-$.010 & $-$.107 $\to$ +.006 \\
Qwen3 post-trained & +.128 & $-$.395 & +.568 & $-$.035 & $-$.002 $\to$ +.022 \\
Llama-3.1-70B Instruct & $-$.210 & $-$.390 & +.210 & $-$.019 & $-$.025 $\to$ +.012 \\
\midrule
Minitaur vs.\ Llama-8B & $-$.044 & +.015 & $-$.049 & $-$.006 & +.022 $\to$ +.005 \\
Centaur-70B vs.\ Llama-70B & $-$.392 & $-$.331 & $-$.026 & $-$.026 & +.029 $\to$ +.016 \\
Llama-70B vs.\ Llama-8B & +.331 & +.381 & $-$.036 & $-$.014 & +.019 $\to$ +.012 \\
\bottomrule
\end{tabular}
\caption{OpinionQA (1,494 questions, 15 survey waves): change in expected NLL of a respondent's answer (nats; + = less human-like), split by Proposition~\ref{prop:decomp}. Option bias is omitted ($\leq$.012 in absolute value). Rep.: change in the representativeness score of \citet{santurkar2023whose} (+ = more representative), raw $\to$ after the cross-validated temperature and option bias. All parts with confidence intervals in Appendix~\ref{app:opinionqa}.}
\label{tab:opinion}
\end{table*}

T\"ulu~3 DPO's NLL is one-sixth confidence (.119 of .718). Calibrated, it beats the cognitive model in 21 domains instead of 8, and its knowledge is only .054 behind its base. Every post-trained model is more over-confident than its base (Table~\ref{tab:cog}), and its raw verdict against the cognitive model is always the less favourable one: it changes in 2 (Llama Instruct), 3 (T\"ulu SFT), 4 (Qwen2.5), 7 (Qwen3), 13 (T\"ulu DPO) and 14 (T\"ulu RLVR) domains, all in the model's favour. Along the T\"ulu pipeline, SFT adds little confidence (.011 against .004 for the base) and preference optimisation most of it (.119--.125). Post-training need not cost knowledge: Qwen3's post-trained model knows more than its base (.555 against .579), and Llama-8B Instruct, with almost no added confidence (.008), loses a little knowledge (.022). The confidence term is largest where each person answers few questions or the same question in isolation: for T\"ulu DPO, .588 in a study of intertemporal choices, .350 in digit span and .336 in one-shot choices between described lotteries. Figure~\ref{fig:cogpost} shows every post-trained model study by study.

\paragraph{Unseen experiments.} On Psych-201 (Table~\ref{tab:pairs}), seven of eight chat models have a higher raw NLL than their base. On choice experiments from the second response on, the temperature term is 89\% of the gap for Qwen3, 77\% for Qwen2.5, 75--76\% for T\"ulu DPO and RLVR and 68\% for OLMo-2; Llama-8B Instruct is the one family where knowledge dominates, as on Psych-101. The over-confidence belongs to the model, not the task: one temperature per model, fitted on other experiments, removes 49--73\% of the gap (T\"ulu DPO .239 $\to$ .068). The knowledge lost ranges from
.004 (Qwen3) to .114 (OLMo-2 DPO) and again appears at the preference step (T\"ulu SFT .001, DPO .050, RLVR no further). This reconciles the two observations of \citet{binz2026posttraining}: accuracy does fall (0.8--4.8 points in the families that lose knowledge), yet most of the likelihood gap is a temperature. The pattern holds when chat models are scored in their own chat template (Appendix~\ref{app:template}); for free numbers and text, which cannot be split, the gap after temperature is three to five times larger. At 70B (16-experiment pilot) the raw score even favours the chat model ($-.026$), entirely through the first response, while its calibrated knowledge is worse (+.018 [+.003, +.033]).

\paragraph{Opinions.} On survey opinions the pattern is strongest (Table~\ref{tab:opinion}). The loss of representativeness reported for chat models \citep{santurkar2023whose} is almost entirely temperature (+.20 to +1.38 nats), while the knowledge term slightly favours every chat model ($-.002$ to $-.035$); after calibration every chat model is at least as representative of the U.S. population as its base. Several chat models also put more probability on the answer letters (Qwen3 $-.395$, Llama-70B $-.390$), which hides part of their over-confidence in the raw score: at 70B the raw score again ranks the chat model as more human-like ($-.210$).

%---------------------------------------------------------------------
\subsection{On new experiments, training on behaviour mostly teaches the answer format}
\label{sec:format}

\begin{figure}[!t]
  \centering
  \includegraphics[width=\columnwidth]{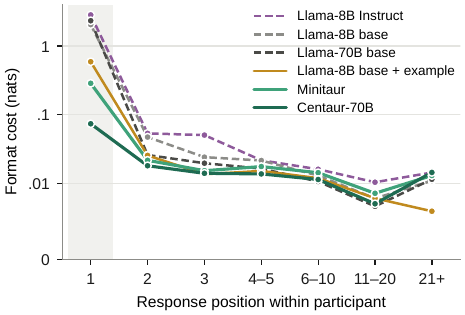}
  \caption{Format cost, $-\log p(C)$, by response position (44 Psych-201 choice experiments).}
  \label{fig:position}
\end{figure}

On a participant's first response, base and chat models put only 6--13\% of their probability on valid options (2.1--2.8 nats; Figure~\ref{fig:position}); after one response is visible it falls to .02--.05. Format is therefore 49--59\% of their likelihood on the first response, 27--35\% over five, 14--19\% over twenty and 9--13\% over 65.

\paragraph{Behavioural fine-tuning.} Centaur-70B and Minitaur improve on their bases by .179 and .157 nats, of which 67\% and 76\% come from first responses: after 160 training transcripts in this format, they expect a short answer after \resp{}, while their bases have not yet seen one. An example in the prompt supplies much of this: prepending one 28-trial transcript of an unrelated Psych-101 task, the Iowa gambling task \citep{steingroever2015data}, improves Llama-8B by .113 nats, 69\% of Minitaur's gain on the same responses (90\% at 70B), almost all on first responses, while its knowledge term barely moves ($-.005$). Other example transcripts give similar results (Appendix~\ref{app:prefix}). On Psych-101, with familiar experiments and long records, the same fine-tuning is 86\% knowledge.

\paragraph{Beneath the format.} With the example prompt given to both, Minitaur still gains $-.026$ in knowledge (exp CI [$-.044$, $-.008$]), as much as scaling from 8B to 70B. Scale changes nothing but knowledge: it improves the Psych-201 score by .088 nats [.084, .091], of which .021 comes from first responses, and on choice experiments from the second response on the whole gain is knowledge ($-.032$), with temperature ($+.001$), option bias ($-.002$) and format ($-.001$) near zero. The two kinds of knowledge are complementary: combining the logits of two models in a per-experiment logistic stack \citep{wolpert1992stacked}, adding Minitaur to the 70B base gains .026 nats (exp CI [.015, .039]) and the reverse .027, while adding any other 8B model to the 70B base gains at most .002 (Appendix~\ref{app:stack}). Scale's advantage is largest early in a transcript, while Minitaur's grows later and sits in experiments where people learn from feedback. Later in long transcripts all models lean more on the person's own
history, and every gap keeps its sign and main part at about half its size (Appendix~\ref{app:longctx}).

%---------------------------------------------------------------------
\subsection{What behavioural data teaches: sensitivity to reward}
\label{sec:outcome}

\begin{figure}[!t]
  \centering
  \includegraphics[width=\columnwidth]{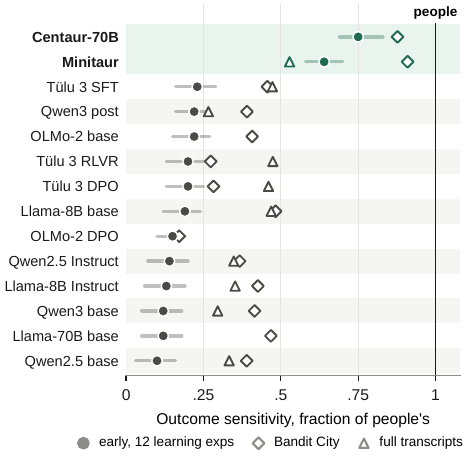}
  \caption{Calibrated outcome sensitivity as a fraction of people's. Circles: 12 learning experiments, first
  4,096 tokens (95\% CI); diamonds: Bandit City; triangles: the 12 experiments over full transcripts.}
  \label{fig:sens}
\end{figure}

People repeat a choice more often after it paid off \citep{daw2011model}. We measure \emph{outcome sensitivity} as $P(\text{stay}\mid\text{better outcome})-P(\text{stay}\mid\text{worse outcome})$, for people from their choices and for models from their predicted probability of repeating the previous choice, on the same trials. Over-confidence exaggerates any such contrast (OLMo-2 DPO reaches 58\% of the human effect raw and 15\% calibrated), so each model's stay probability is first calibrated as $\sigma(az)$, with $z$ its log-odds and $a$ fitted on other participants; $a$
cannot create a difference the model does not predict.

\paragraph{Pretrained models under-react to reward.} The largest single source of Minitaur's extra knowledge is Bandit City \citep{jagadish2023zero}, four experiments absent from Psych-101 in which people choose among six slot-machine keys and see the coins they win. People stay with a key 9\% of the time after its worst outcomes and 66\% after its best; Llama models go from 21\% to 50\% at 8B and 70B alike, the chat model is flatter still, and Minitaur (11\% $\to$ 63\%) and Centaur-70B (12\% $\to$ 61\%) follow people (Figure~\ref{fig:teaser}d). Across 12 further learning experiments (two-step, go/no-go and food-reward tasks; \citealp{castro2022explicit,moutoussis2018change,dezfouli2019models}), people show a sensitivity of .152 [.124, .177] early in a session. The twelve models not trained on behaviour capture 10--23\% of it, Minitaur 64\% [58, 70] and Centaur-70B 75\% [69, 83] (Figure~\ref{fig:sens}); the pattern holds in 11 of 12 experiments and with the three paradigms weighted equally (2--39\% against 77--91\%).

\paragraph{Not number reading, scale or prompting.} In the two-step task outcomes are words (``you received a coin''), and the deficit is the same (.008--.035 against .153 for people); the 70B base is no better than the 8B base (12\% against 19\%); the example prompt, itself a reward-learning transcript, fixes format but not sensitivity (.20 $\to$ .22); and asking open models which key the participant will press next lowers it (Llama-70B base .49 $\to$ .18 on a Bandit City subset). The deficit is in magnitude, not in who reacts: across 382 participants these models rank individual sensitivity well ($r=.62$--$.81$) but predict too weak a reaction for everyone. Two frontier chat models asked directly reach .82--.85 (Appendix~\ref{app:frontier}).

\paragraph{A prior that a long history partly replaces.} The first 4,096 tokens cover only 12\% of the two-step trials. Over full transcripts (ten 8B models), models not trained on behaviour learn the effect from the person's own history: in the two-step task their sensitivity is .025--.053 on trials 1--50, against .112 for Minitaur and .146 for people, and beyond the first 4,096 tokens the Llama-based models capture 49--51\% of the human effect, as Minitaur does (47\% [45, 49]). In go/no-go and food reward Minitaur stays ahead (91\% against 66--79\%). Behavioural fine-tuning therefore supplies sensitivity to reward from the first trials, and no model reaches more than about half of the human effect late in a session.

\paragraph{How much of the gain it explains.} Adding a reward-dependent stay bias, fitted on other participants, to each model's calibrated prediction closes 36\% [30, 41] of Minitaur's advantage over its base on the stay/switch trials of the 16 learning experiments (Centaur-70B: 34\% [29, 40]; over full transcripts 39\%). It adds almost nothing to the behaviour-trained models and the same amount to the 8B and 70B base models, so scale does not supply it. Sensitivity to reward is thus about a third of what behavioural training adds on learning tasks; the rest lies in structure that one reward term cannot express.

%=====================================================================
\section{Discussion}
\label{sec:discussion}

\paragraph{Measuring progress toward a model of human behaviour.} The likelihood of human responses measures knowledge for cognitive models and for language models given a long record of a person. For post-trained models, and for the short records of everyday use, it also measures format and confidence, and verdicts flip: up to 14 of 33 domains change sides, always in the language model's favour, and at 70B the raw score favours a chat model whose calibrated knowledge is worse. We recommend reporting (i) the first response separately, (ii) a cross-validated temperature per experiment, or one per model fitted on other experiments when no target data is available, (iii) the three parts on choice tasks, and (iv) experiment- or study-level intervals. Our code computes all four.

\paragraph{Simulated participants.} The decomposition is practical: format and over-confidence, the two parts that dominate in short records, are removed by one example transcript and one temperature fitted on a few real people, while sensitivity to reward is not fixed by any prompt we tried.

\paragraph{What text already knows about people.} Base models trained only on text outperform expert theories in most of the 33 domains once their knowledge is read off, and post-training changes mainly how sure they are. The parts also say how to build a model of people: a pretrained model already supplies most of the knowledge, a fitted temperature removes over-confidence, one example transcript supplies the format, and behavioural data supplies priors such as sensitivity to reward that text does not.

%=====================================================================
\section{Conclusion}
\label{sec:conclusion}

The likelihood of what people did is the central yardstick for how close language models come to a unified model of human behaviour. Separating it into format, confidence and knowledge shows that with the short records of everyday use much of it is format, that given a long record pretraining already holds a model of people that rivals expert theories, that post-training mostly makes models over-confident about people rather than ignorant of them, and that training on behaviour teaches the answer format together with priors, such as sensitivity to reward, that text does not
provide.

\FloatBarrier

%=====================================================================
\section*{Limitations}

The decomposition is exact for choice tasks: 44 Psych-201 experiments and 33 Psych-101 studies. Where key letters vary
between participants, confidence is a temperature only; for free numbers and text, chat models show larger residual gaps
that we do not divide into format and knowledge. The cognitive models are used as released, with parameters fitted
jointly on training participants, and are compared at the level of studies. We study one behavioural signature, outcome
sensitivity, in 16 experiments from four paradigms, ten of them from one two-step study. The main Psych-201 run scores
the first 4,096 tokens of each transcript; the 32,768-token checks cover three 8B models for the decomposition and ten
for outcome sensitivity. Chat models are scored on plain text, as in the work we build on; the chat-template check and
the 70B Instruct model cover a 16-experiment pilot. The frontier results are a small pilot elicited by asking. OpinionQA
concerns one country, and Psych-101 and Psych-201 participants were recruited mostly in Western countries.

\section*{Ethics statement}

We use published, anonymised behavioural data under their original licences. Our results caution against using
simulated participants in place of people in learning tasks without validation; they do not support replacing human
participants.

\bibliography{references}

@article{binz2025centaur,
  title={A foundation model to predict and capture human cognition},
  author={Binz, Marcel and Akata, Elif and Bethge, Matthias and Br{\"a}ndle, Franziska and Callaway, Fred and Coda-Forno, Julian and Dayan, Peter and Demircan, Can and Eckstein, Maria K and {\'E}ltet{\H{o}}, No{\'e}mi and others},
  journal={Nature},
  volume={644},
  number={8078},
  pages={1002--1009},
  year={2025},
  publisher={Nature Publishing Group UK, London}
}

@misc{psych201,
  title        = {{Psych-201}},
  author       = {Binz, Marcel and others},
  year         = {2026},
  howpublished = {\url{https://huggingface.co/datasets/marcelbinz/Psych-201}},
  note         = {Dataset introduced in \citet{binz2026posttraining}}
}

@article{binz2026posttraining,
  title={Post-training makes large language models less human-like},
  author={Binz, Marcel and Akata, Elif and Almaatouq, Abdullah and Alsobay, Mohammed and Ariasov, Oleksii and Br{\"a}ndle, Franziska and Broska, David and Burton, Jason W and Busch, Nuno and Callaway, Frederick and others},
  journal={arXiv preprint arXiv:2605.07632},
  year={2026}
}

@article{argyle2023out,
  title={Out of one, many: Using language models to simulate human samples},
  author={Argyle, Lisa P and Busby, Ethan C and Fulda, Nancy and Gubler, Joshua R and Rytting, Christopher and Wingate, David},
  journal={Political Analysis},
  volume={31},
  number={3},
  pages={337--351},
  year={2023},
  publisher={Cambridge University Press}
}

@inproceedings{aher2023using,
  title={Using large language models to simulate multiple humans and replicate human subject studies},
  author={Aher, Gati V and Arriaga, Rosa I and Kalai, Adam Tauman},
  booktitle={International conference on machine learning},
  pages={337--371},
  year={2023},
  organization={PMLR}
}

@inproceedings{santurkar2023whose,
  title={Whose opinions do language models reflect?},
  author={Santurkar, Shibani and Durmus, Esin and Ladhak, Faisal and Lee, Cinoo and Liang, Percy and Hashimoto, Tatsunori},
  booktitle={International conference on machine learning},
  pages={29971--30004},
  year={2023},
  organization={PMLR}
}

@article{binz2023using,
  title={Using cognitive psychology to understand GPT-3},
  author={Binz, Marcel and Schulz, Eric},
  journal={Proceedings of the National Academy of Sciences},
  volume={120},
  number={6},
  pages={e2218523120},
  year={2023},
  publisher={National Academy of Sciences}
}

@article{kadavath2022language,
  title={Language models (mostly) know what they know},
  author={Kadavath, Saurav and Conerly, Tom and Askell, Amanda and Henighan, Tom and Drain, Dawn and Perez, Ethan and Schiefer, Nicholas and Hatfield-Dodds, Zac and DasSarma, Nova and Tran-Johnson, Eli and others},
  journal={arXiv preprint arXiv:2207.05221},
  year={2022}
}

@inproceedings{tian2023just,
  title={Just ask for calibration: Strategies for eliciting calibrated confidence scores from language models fine-tuned with human feedback},
  author={Tian, Katherine and Mitchell, Eric and Zhou, Allan and Sharma, Archit and Rafailov, Rafael and Yao, Huaxiu and Finn, Chelsea and Manning, Christopher D},
  booktitle={Proceedings of the 2023 Conference on Empirical Methods in Natural Language Processing},
  pages={5433--5442},
  year={2023}
}

@article{grattafiori2024llama3,
  title   = {The {Llama} 3 Herd of Models},
  author  = {Grattafiori, Aaron and others},
  journal = {arXiv preprint arXiv:2407.21783},
  year    = {2024}
}

@article{lambert2024tulu3,
  title   = {{T\"ulu} 3: Pushing Frontiers in Open Language Model Post-Training},
  author  = {Lambert, Nathan and Morrison, Jacob and Pyatkin, Valentina and Huang, Shengyi and Ivison, Hamish and Brahman, Faeze and Miranda, Lester James V. and Liu, Alisa and Dziri, Nouha and Lyu, Shane and others},
  journal = {arXiv preprint arXiv:2411.15124},
  year    = {2024}
}

@inproceedings{olmo2024olmo2,
  title={2 OLMo 2 furious (COLM’s version)},
  author={Walsh, Evan Pete and Soldaini, Luca and Groeneveld, Dirk and Lo, Kyle and Arora, Shane and Bhagia, Akshita and Gu, Yuling and Huang, Shengyi and Jordan, Matt and Lambert, Nathan and others},
  booktitle={Second Conference on Language Modeling},
  year={2025}
}

@article{qwen2024qwen25,
  title   = {{Qwen2.5} Technical Report},
  author  = {{Qwen Team}},
  journal = {arXiv preprint arXiv:2412.15115},
  year    = {2024}
}

@article{yang2025qwen3,
  title   = {{Qwen3} Technical Report},
  author  = {Yang, An and others},
  journal = {arXiv preprint arXiv:2505.09388},
  year    = {2025}
}

@article{dettmers2023qlora,
  title={Qlora: Efficient finetuning of quantized llms},
  author={Dettmers, Tim and Pagnoni, Artidoro and Holtzman, Ari and Zettlemoyer, Luke},
  journal={Advances in neural information processing systems},
  volume={36},
  pages={10088--10115},
  year={2023}
}

@article{wolpert1992stacked,
  title={Stacked generalization},
  author={Wolpert, David H},
  journal={Neural networks},
  volume={5},
  number={2},
  pages={241--259},
  year={1992},
  publisher={Elsevier}
}

@article{jagadish2023zero,
  title   = {Zero-shot compositional reasoning in a reinforcement learning setting},
  author  = {Jagadish, Akshay K. and Binz, Marcel and Saanum, Tankred and Wang, Jane X. and Schulz, Eric},
  journal = {PsyArXiv},
  year    = {2023},
  doi     = {10.31234/osf.io/ymve5}
}

@article{daw2011model,
  title={Model-based influences on humans' choices and striatal prediction errors},
  author={Daw, Nathaniel D and Gershman, Samuel J and Seymour, Ben and Dayan, Peter and Dolan, Raymond J},
  journal={Neuron},
  volume={69},
  number={6},
  pages={1204--1215},
  year={2011},
  publisher={Elsevier}
}

@article{castro2022explicit,
  title={Explicit knowledge of task structure is a primary determinant of human model-based action},
  author={Castro-Rodrigues, Pedro and Akam, Thomas and Snorasson, Ivar and Camacho, Marta and Paix{\~a}o, Vitor and Maia, Ana and Barahona-Corr{\^e}a, J Bernardo and Dayan, Peter and Simpson, H Blair and Costa, Rui M and others},
  journal={Nature human behaviour},
  volume={6},
  number={8},
  pages={1126--1141},
  year={2022},
  publisher={Nature Publishing Group UK, London}
}

@article{moutoussis2018change,
  title={Change, stability, and instability in the Pavlovian guidance of behaviour from adolescence to young adulthood},
  author={Moutoussis, Michael and Bullmore, Edward T and Goodyer, Ian M and Fonagy, Peter and Jones, Peter B and Dolan, Raymond J and Dayan, Peter and Neuroscience in Psychiatry Network Research Consortium},
  journal={PLoS computational biology},
  volume={14},
  number={12},
  pages={e1006679},
  year={2018},
  publisher={Public Library of Science, San Francisco, CA USA}
}

@article{dezfouli2019models,
  title={Models that learn how humans learn: The case of decision-making and its disorders},
  author={Dezfouli, Amir and Griffiths, Kristi and Ramos, Fabio and Dayan, Peter and Balleine, Bernard W},
  journal={PLoS computational biology},
  volume={15},
  number={6},
  pages={e1006903},
  year={2019},
  publisher={Public Library of Science, San Francisco, CA USA}
}

@article{steingroever2015data,
  title={Data from 617 healthy participants performing the Iowa Gambling Task: A “many labs” collaboration},
  author={Steingroever, Helen and Fridberg, Daniel J and Horstmann, Annette and Kjome, Kimberly L and Kumari, Veena and Lane, Scott D and Maia, Tiago V and McClelland, James L and Pachur, Thorsten and Premkumar, Preethi and others},
  journal={Journal of Open Psychology Data},
  volume={3},
  number={1},
  year={2015},
  publisher={Ubiquity Press}
}

@article{hebart2023things,
  title={THINGS-data, a multimodal collection of large-scale datasets for investigating object representations in human brain and behavior},
  author={Hebart, Martin N and Contier, Oliver and Teichmann, Lina and Rockter, Adam H and Zheng, Charles Y and Kidder, Alexis and Corriveau, Anna and Vaziri-Pashkam, Maryam and Baker, Chris I},
  journal={Elife},
  volume={12},
  pages={e82580},
  year={2023},
  publisher={eLife Sciences Publications, Ltd}
}

@article{wilson2019ten,
  title={Ten simple rules for the computational modeling of behavioral data},
  author={Wilson, Robert C and Collins, Anne GE},
  journal={elife},
  volume={8},
  pages={e49547},
  year={2019},
  publisher={eLife Sciences Publications, Ltd}
}

@inproceedings{bourgin2019cognitive,
  title={Cognitive model priors for predicting human decisions},
  author={Bourgin, David D and Peterson, Joshua C and Reichman, Daniel and Russell, Stuart J and Griffiths, Thomas L},
  booktitle={International conference on machine learning},
  pages={5133--5141},
  year={2019},
  organization={PMLR}
}

@article{peterson2021using,
  title={Using large-scale experiments and machine learning to discover theories of human decision-making},
  author={Peterson, Joshua C and Bourgin, David D and Agrawal, Mayank and Reichman, Daniel and Griffiths, Thomas L},
  journal={Science},
  volume={372},
  number={6547},
  pages={1209--1214},
  year={2021},
  publisher={American Association for the Advancement of Science}
}

@article{oh2023surprisal,
  title={Why does surprisal from larger transformer-based language models provide a poorer fit to human reading times?},
  author={Oh, Byung-Doh and Schuler, William},
  journal={Transactions of the Association for Computational Linguistics},
  volume={11},
  pages={336--350},
  year={2023},
  publisher={MIT Press, One Broadway, 12th Floor, Cambridge, Massachusetts 02142, USA~…}
}

@inproceedings{zhao2021calibrate,
  title={Calibrate before use: Improving few-shot performance of language models},
  author={Zhao, Zihao and Wallace, Eric and Feng, Shi and Klein, Dan and Singh, Sameer},
  booktitle={International conference on machine learning},
  pages={12697--12706},
  year={2021},
  organization={Pmlr}
}

@inproceedings{meister2025benchmarking,
  title={Benchmarking distributional alignment of large language models},
  author={Meister, Nicole and Guestrin, Carlos and Hashimoto, Tatsunori B},
  booktitle={Proceedings of the 2025 Conference of the Nations of the Americas Chapter of the Association for Computational Linguistics: Human Language Technologies (Volume 1: Long Papers)},
  pages={24--49},
  year={2025}
}

@article{brocker2009reliability,
  title={Reliability, sufficiency, and the decomposition of proper scores},
  author={Br{\"o}cker, Jochen},
  journal={Quarterly Journal of the Royal Meteorological Society: A journal of the atmospheric sciences, applied meteorology and physical oceanography},
  volume={135},
  number={643},
  pages={1512--1519},
  year={2009},
  publisher={Wiley Online Library}
}

@inproceedings{kull2015novel,
  title={Novel decompositions of proper scoring rules for classification: Score adjustment as precursor to calibration},
  author={Kull, Meelis and Flach, Peter},
  booktitle={Joint European Conference on Machine Learning and Knowledge Discovery in Databases},
  pages={68--85},
  year={2015},
  organization={Springer}
}

@inproceedings{liu2024temperature,
  title={Temperature-scaling surprisal estimates improve fit to human reading times--but does it do so for the “right reasons”?},
  author={Liu, Tong and {\v{S}}krjanec, Iza and Demberg, Vera},
  booktitle={Proceedings of the 62nd Annual Meeting of the Association for Computational Linguistics (Volume 1: Long Papers)},
  pages={9598--9619},
  year={2024}
}

@article{yuan2026human,
  title={Are Human-Aligned Models Models of Humans? A Turing-Test Gap in Preference Alignment},
  author={Yuan, Suqin and Lin, Runqi and Li, Muyang and Hong, Guanzhe and Gu, Jindong and Feng, Lei and Russell, Chris and Liu, Tongliang},
  journal={arXiv preprint arXiv:2609.23640},
  year={2026}
}

@book{newell1990unified,
  title     = {Unified Theories of Cognition},
  author    = {Newell, Allen},
  publisher = {Harvard University Press},
  address   = {Cambridge, MA},
  year      = {1990}
}

@article{anderson2004integrated,
  title={An integrated theory of the mind.},
  author={Anderson, John R and Bothell, Daniel and Byrne, Michael D and Douglass, Scott and Lebiere, Christian and Qin, Yulin},
  journal={Psychological review},
  volume={111},
  number={4},
  pages={1036},
  year={2004},
  publisher={American Psychological Association}
}

\appendix

\section{Psych-101 details}
\label{app:p101}
\paragraph{Data and check.} Psych-101-test contains 6,561 transcripts; we keep the 6,050 of the 37 studies with a
released domain-specific cognitive model and score them as plain text with a BOS token up to 32,768 tokens, which
matches the released number of scored responses in every study. Against the released per-study NLLs of Centaur-8B
(Minitaur) on the 34 studies with the standard metric: $r=.995$, median absolute difference .005, mean difference $-.001$;
for Llama-8B base against the released 4-bit Llama-8B, $r=.984$, mean difference $-.023$ (ours runs in bfloat16). In
both, two studies of decisions from description and from experience are lower for ours (by .05--.24). Our 70B base
reproduces the released per-response NLLs of the 4-bit 70B base to within .001 in all 34 studies, including these two
(.757 and .434), while the released per-study table lists .913 and .650 for the same model; the gap on these two studies
therefore lies in the released per-study table, not in our scoring.
\paragraph{Per-participant choice sets.} A participant's set is the responses covering at least 1\% of their responses
that also appear as a word outside \resp{$\cdot$}, kept if it has 2--12 options covering at least 95\% of the
responses and their first tokens are distinct. Studies are included if at least 90\% of their responses fall in such
sets. The cognitive model's NLL is the released mean over all of a study's responses. Qwen tokenizers need more tokens
per transcript, so at 32,768 tokens they score 991,557 responses against 992,867 for Llama (0.13\% fewer).
\paragraph{Per study.} Tables~\ref{tab:p101papers} and~\ref{tab:p101paperspost} give every study, and
Figure~\ref{fig:cogpost} shows the post-trained models not in Figure~\ref{fig:cog}.

\begin{table*}[t]
\centering\scriptsize
\setlength{\tabcolsep}{3.5pt}
\begin{tabular}{l r rr rr rr rr}
\toprule
Paper & cog. & \multicolumn{2}{c}{Llama-8B} & \multicolumn{2}{c}{Minitaur} & \multicolumn{2}{c}{Instruct} & \multicolumn{2}{c}{Llama-70B} \\
\cmidrule(lr){3-4} \cmidrule(lr){5-6} \cmidrule(lr){7-8} \cmidrule(lr){9-10}
 & & raw & knowl. & raw & knowl. & raw & knowl. & raw & knowl. \\
\midrule
badham2017deficits & .640 & \textbf{.604} & \textbf{.598} & \textbf{.553} & \textbf{.551} & \textbf{.617} & \textbf{.597} & \textbf{.583} & \textbf{.577} \\
bahrami2020four & .939 & \textbf{.897} & \textbf{.881} & \textbf{.714} & \textbf{.714} & \textbf{.923} & \textbf{.906} & \textbf{.881} & \textbf{.865} \\
enkavi2019adaptivenback & .579 & \textbf{.556} & \textbf{.553} & \textbf{.432} & \textbf{.431} & \textbf{.556} & \textbf{.554} & \textbf{.521} & \textbf{.515} \\
enkavi2019digitspan & .936 & \textbf{.737} & \textbf{.720} & \textbf{.577} & \textbf{.576} & \textbf{.780} & \textbf{.741} & \textbf{.661} & \textbf{.646} \\
enkavi2019recentprobes & .387 & \textbf{.339} & \textbf{.328} & \textbf{.265} & \textbf{.266} & \textbf{.371} & \textbf{.336} & \textbf{.343} & \textbf{.298} \\
feng2021dynamics & .551 & \textbf{.363} & \textbf{.364} & \textbf{.228} & \textbf{.227} & \textbf{.373} & \textbf{.371} & \textbf{.422} & \textbf{.424} \\
flesch2018comparing & .589 & \textbf{.449} & \textbf{.448} & \textbf{.394} & \textbf{.393} & \textbf{.451} & \textbf{.449} & \textbf{.505} & \textbf{.498} \\
frey2017cct & .262 & \textbf{.226} & \textbf{.222} & \textbf{.192} & \textbf{.192} & \textbf{.232} & \textbf{.230} & \textbf{.226} & \textbf{.224} \\
frey2017risk & .092 & \textbf{.078} & \textbf{.076} & \textbf{.067} & \textbf{.067} & \textbf{.085} & \textbf{.078} & \textbf{.079} & \textbf{.077} \\
gershman2018deconstructing & .408 & \textbf{.398} & \textbf{.390} & \textbf{.310} & \textbf{.307} & .438 & .423 & \textbf{.384} & \textbf{.373} \\
gershman2020reward & .756 & \textbf{.709} & \textbf{.698} & \textbf{.559} & \textbf{.559} & \textbf{.723} & \textbf{.717} & \textbf{.637} & \textbf{.630} \\
hebart2023things & .834 & 1.117 & 1.098 & \textbf{.827} & \textbf{.826} & 1.138 & 1.098 & 1.139 & 1.098 \\
hilbig2014generalized & .192 & .234 & .218 & \textbf{.094} & \textbf{.094} & .268 & .235 & \textbf{.150} & \textbf{.139} \\
kool2016when & .591 & .610 & .597 & \textbf{.498} & \textbf{.497} & .669 & .656 & .597 & \textbf{.581} \\
kool2017cost & .643 & \textbf{.607} & \textbf{.598} & \textbf{.522} & \textbf{.522} & .669 & .680 & \textbf{.607} & \textbf{.595} \\
lefebvre2017behavioural & .499 & .562 & .518 & \textbf{.485} & \textbf{.474} & .572 & .528 & .537 & .508 \\
levering2020revisiting & .534 & \textbf{.507} & \textbf{.481} & \textbf{.439} & \textbf{.427} & .543 & \textbf{.493} & \textbf{.514} & \textbf{.487} \\
ludwig2023human & .606 & \textbf{.591} & \textbf{.586} & \textbf{.515} & \textbf{.515} & .621 & .615 & \textbf{.604} & \textbf{.600} \\
peterson2021using & .656 & \textbf{.531} & \textbf{.505} & \textbf{.438} & \textbf{.438} & \textbf{.614} & \textbf{.564} & \textbf{.534} & \textbf{.504} \\
plonsky2018when & .661 & \textbf{.389} & \textbf{.385} & \textbf{.350} & \textbf{.349} & \textbf{.430} & \textbf{.417} & \textbf{.412} & \textbf{.405} \\
ruggeri2022globalizability & .659 & .779 & \textbf{.647} & \textbf{.456} & \textbf{.455} & .830 & \textbf{.645} & .758 & \textbf{.633} \\
sadeghiyeh2020temporal & .682 & \textbf{.655} & \textbf{.648} & \textbf{.622} & \textbf{.613} & \textbf{.661} & \textbf{.652} & \textbf{.652} & \textbf{.645} \\
schulz2020finding & 1.011 & \textbf{.849} & \textbf{.840} & \textbf{.659} & \textbf{.657} & \textbf{.913} & \textbf{.894} & \textbf{.810} & \textbf{.801} \\
somerville2017charting & .586 & \textbf{.484} & \textbf{.473} & \textbf{.350} & \textbf{.350} & \textbf{.507} & \textbf{.498} & \textbf{.499} & \textbf{.486} \\
speekenbrink2008learning & .627 & \textbf{.580} & \textbf{.574} & \textbf{.563} & \textbf{.563} & \textbf{.623} & \textbf{.598} & \textbf{.576} & \textbf{.565} \\
steingroever2015data & 1.179 & \textbf{1.021} & \textbf{.985} & \textbf{.907} & \textbf{.907} & \textbf{1.043} & \textbf{1.018} & \textbf{.988} & \textbf{.975} \\
tomov2021multitask & 1.030 & \textbf{.663} & \textbf{.659} & \textbf{.588} & \textbf{.590} & \textbf{.757} & \textbf{.749} & \textbf{.660} & \textbf{.645} \\
waltz2020differential & .518 & \textbf{.286} & \textbf{.281} & \textbf{.151} & \textbf{.151} & \textbf{.303} & \textbf{.298} & \textbf{.255} & \textbf{.250} \\
wilson2014humans & .640 & \textbf{.537} & \textbf{.531} & \textbf{.451} & \textbf{.449} & \textbf{.548} & \textbf{.541} & \textbf{.549} & \textbf{.541} \\
wu2023chunking & .196 & \textbf{.194} & \textbf{.188} & \textbf{.177} & \textbf{.177} & .208 & .201 & \textbf{.190} & \textbf{.186} \\
wulff2018description & .611 & .774 & .679 & \textbf{.563} & \textbf{.563} & .843 & .688 & .751 & .663 \\
wulff2018sampling & .545 & \textbf{.429} & \textbf{.418} & \textbf{.380} & \textbf{.379} & \textbf{.453} & \textbf{.439} & \textbf{.433} & \textbf{.424} \\
xiong2023neural & .438 & \textbf{.364} & \textbf{.363} & \textbf{.320} & \textbf{.319} & \textbf{.382} & \textbf{.367} & \textbf{.383} & \textbf{.373} \\
\midrule
mean & .608 & .549 & .532 & .444 & .442 & .580 & .554 & .541 & .522 \\
\bottomrule
\end{tabular}
\caption{Psych-101 held-out participants, per paper: NLL per response of the released domain-specific cognitive model (cog.) and of each language model, raw and its knowledge term (per-participant choice sets, temperature cross-validated per experiment); Llama-3.1 base, behaviour-trained and Instruct models. Bold: lower than the cognitive model.}
\label{tab:p101papers}
\end{table*}

\begin{table*}[t]
\centering\scriptsize
\setlength{\tabcolsep}{3.5pt}
\begin{tabular}{l r rr rr rr rr rr rr rr}
\toprule
Paper & cog. & \multicolumn{2}{c}{T\"ulu SFT} & \multicolumn{2}{c}{T\"ulu DPO} & \multicolumn{2}{c}{T\"ulu RLVR} & \multicolumn{2}{c}{Qwen2.5 base} & \multicolumn{2}{c}{Qwen2.5 Inst.} & \multicolumn{2}{c}{Qwen3 base} & \multicolumn{2}{c}{Qwen3 post} \\
\cmidrule(lr){3-4} \cmidrule(lr){5-6} \cmidrule(lr){7-8} \cmidrule(lr){9-10} \cmidrule(lr){11-12} \cmidrule(lr){13-14} \cmidrule(lr){15-16}
 & & raw & knowl. & raw & knowl. & raw & knowl. & raw & knowl. & raw & knowl. & raw & knowl. & raw & knowl. \\
\midrule
badham2017deficits & .640 & \textbf{.616} & \textbf{.602} & .773 & \textbf{.616} & .795 & \textbf{.617} & \textbf{.584} & \textbf{.581} & \textbf{.617} & \textbf{.595} & \textbf{.629} & \textbf{.610} & \textbf{.601} & \textbf{.579} \\
bahrami2020four & .939 & \textbf{.903} & \textbf{.891} & 1.101 & .996 & 1.103 & 1.000 & \textbf{.929} & \textbf{.911} & .957 & .951 & 1.060 & .950 & .980 & .940 \\
enkavi2019adaptivenback & .579 & \textbf{.561} & \textbf{.554} & .702 & \textbf{.564} & .713 & \textbf{.564} & \textbf{.566} & \textbf{.561} & .588 & \textbf{.578} & .600 & .592 & \textbf{.571} & \textbf{.564} \\
enkavi2019digitspan & .936 & \textbf{.744} & \textbf{.720} & 1.082 & \textbf{.726} & 1.120 & \textbf{.724} & \textbf{.735} & \textbf{.720} & \textbf{.891} & \textbf{.740} & \textbf{.781} & \textbf{.753} & \textbf{.828} & \textbf{.719} \\
enkavi2019recentprobes & .387 & \textbf{.339} & \textbf{.302} & .540 & \textbf{.299} & .556 & \textbf{.301} & \textbf{.385} & \textbf{.346} & .632 & .421 & .485 & .455 & .483 & \textbf{.322} \\
feng2021dynamics & .551 & \textbf{.359} & \textbf{.356} & \textbf{.412} & \textbf{.361} & \textbf{.417} & \textbf{.365} & \textbf{.388} & \textbf{.382} & \textbf{.437} & \textbf{.441} & \textbf{.475} & \textbf{.474} & \textbf{.439} & \textbf{.442} \\
flesch2018comparing & .589 & \textbf{.454} & \textbf{.453} & \textbf{.553} & \textbf{.475} & \textbf{.566} & \textbf{.476} & \textbf{.521} & \textbf{.498} & \textbf{.508} & \textbf{.505} & \textbf{.494} & \textbf{.491} & \textbf{.471} & \textbf{.469} \\
frey2017cct & .262 & \textbf{.230} & \textbf{.226} & .288 & \textbf{.245} & .289 & \textbf{.246} & \textbf{.237} & \textbf{.235} & \textbf{.253} & \textbf{.250} & \textbf{.253} & \textbf{.241} & .291 & .264 \\
frey2017risk & .092 & \textbf{.077} & \textbf{.076} & .099 & .097 & .100 & .099 & \textbf{.076} & \textbf{.075} & \textbf{.077} & \textbf{.075} & \textbf{.085} & \textbf{.082} & \textbf{.084} & \textbf{.078} \\
gershman2018deconstructing & .408 & \textbf{.403} & \textbf{.394} & .546 & .446 & .549 & .448 & \textbf{.404} & \textbf{.399} & .445 & .440 & .426 & \textbf{.403} & .441 & .418 \\
gershman2020reward & .756 & \textbf{.696} & \textbf{.694} & .825 & \textbf{.714} & .834 & \textbf{.715} & \textbf{.712} & \textbf{.704} & \textbf{.722} & \textbf{.714} & .795 & .769 & \textbf{.693} & \textbf{.693} \\
hebart2023things & .834 & 1.136 & 1.098 & 1.293 & 1.098 & 1.295 & 1.098 & 1.156 & 1.096 & 1.415 & 1.097 & 1.201 & 1.098 & 1.173 & 1.097 \\
hilbig2014generalized & .192 & .200 & \textbf{.178} & \textbf{.186} & \textbf{.174} & .193 & \textbf{.182} & .235 & .206 & .284 & .275 & .550 & .498 & .209 & .196 \\
kool2016when & .591 & .638 & .629 & .855 & .712 & .864 & .714 & .611 & .594 & .643 & .623 & .658 & .631 & .666 & .642 \\
kool2017cost & .643 & \textbf{.637} & \textbf{.636} & .792 & .723 & .805 & .727 & \textbf{.600} & \textbf{.592} & \textbf{.628} & \textbf{.613} & \textbf{.633} & \textbf{.623} & .649 & \textbf{.642} \\
lefebvre2017behavioural & .499 & .588 & .542 & .685 & .594 & .683 & .594 & .584 & .546 & .589 & .562 & .630 & .570 & .640 & .586 \\
levering2020revisiting & .534 & \textbf{.512} & \textbf{.483} & .596 & \textbf{.496} & .608 & \textbf{.497} & \textbf{.519} & \textbf{.490} & .548 & \textbf{.496} & .573 & \textbf{.498} & .537 & \textbf{.503} \\
ludwig2023human & .606 & .613 & .609 & .827 & .789 & .827 & .790 & \textbf{.589} & \textbf{.584} & .617 & .614 & .636 & .623 & .613 & \textbf{.601} \\
peterson2021using & .656 & \textbf{.564} & \textbf{.530} & .751 & \textbf{.613} & .751 & \textbf{.611} & \textbf{.531} & \textbf{.509} & \textbf{.589} & \textbf{.545} & \textbf{.632} & \textbf{.544} & \textbf{.607} & \textbf{.552} \\
plonsky2018when & .661 & \textbf{.418} & \textbf{.413} & .674 & \textbf{.544} & .689 & \textbf{.550} & \textbf{.399} & \textbf{.396} & \textbf{.436} & \textbf{.423} & \textbf{.418} & \textbf{.406} & \textbf{.433} & \textbf{.415} \\
ruggeri2022globalizability & .659 & .853 & \textbf{.656} & 1.304 & .665 & 1.269 & .665 & .722 & \textbf{.642} & .983 & \textbf{.648} & .792 & \textbf{.646} & .886 & \textbf{.634} \\
sadeghiyeh2020temporal & .682 & \textbf{.676} & \textbf{.649} & .883 & \textbf{.675} & .891 & \textbf{.676} & \textbf{.675} & \textbf{.657} & .699 & \textbf{.669} & .726 & \textbf{.675} & .699 & \textbf{.670} \\
schulz2020finding & 1.011 & \textbf{.860} & \textbf{.851} & \textbf{.997} & \textbf{.937} & \textbf{1.005} & \textbf{.943} & \textbf{.887} & \textbf{.871} & \textbf{.930} & \textbf{.926} & \textbf{.899} & \textbf{.881} & \textbf{.900} & \textbf{.884} \\
somerville2017charting & .586 & \textbf{.477} & \textbf{.470} & \textbf{.548} & \textbf{.471} & \textbf{.549} & \textbf{.474} & \textbf{.496} & \textbf{.483} & \textbf{.547} & \textbf{.539} & \textbf{.564} & \textbf{.545} & \textbf{.532} & \textbf{.529} \\
speekenbrink2008learning & .627 & \textbf{.566} & \textbf{.556} & .671 & .657 & .688 & .675 & \textbf{.573} & \textbf{.563} & \textbf{.580} & \textbf{.578} & \textbf{.587} & \textbf{.567} & \textbf{.604} & \textbf{.590} \\
steingroever2015data & 1.179 & \textbf{1.040} & \textbf{1.008} & 1.319 & \textbf{1.166} & 1.324 & \textbf{1.170} & \textbf{1.041} & \textbf{1.010} & \textbf{1.038} & \textbf{1.023} & \textbf{1.106} & \textbf{1.018} & \textbf{1.108} & \textbf{1.038} \\
tomov2021multitask & 1.030 & \textbf{.686} & \textbf{.684} & \textbf{.891} & \textbf{.800} & \textbf{.898} & \textbf{.804} & \textbf{.680} & \textbf{.673} & \textbf{.715} & \textbf{.704} & \textbf{.798} & \textbf{.764} & \textbf{.700} & \textbf{.671} \\
waltz2020differential & .518 & \textbf{.265} & \textbf{.261} & \textbf{.305} & \textbf{.301} & \textbf{.308} & \textbf{.305} & \textbf{.282} & \textbf{.275} & \textbf{.327} & \textbf{.325} & \textbf{.360} & \textbf{.353} & \textbf{.313} & \textbf{.307} \\
wilson2014humans & .640 & \textbf{.539} & \textbf{.528} & .663 & \textbf{.549} & .666 & \textbf{.551} & \textbf{.551} & \textbf{.543} & \textbf{.581} & \textbf{.575} & \textbf{.615} & \textbf{.597} & \textbf{.586} & \textbf{.578} \\
wu2023chunking & .196 & .197 & \textbf{.193} & .238 & \textbf{.196} & .244 & \textbf{.195} & \textbf{.191} & \textbf{.188} & .216 & .198 & .202 & .198 & .226 & \textbf{.192} \\
wulff2018description & .611 & .814 & .679 & 1.077 & .680 & 1.084 & .680 & .791 & .680 & 1.013 & .683 & .927 & .684 & 1.069 & .687 \\
wulff2018sampling & .545 & \textbf{.447} & \textbf{.437} & .783 & .588 & .786 & .589 & \textbf{.433} & \textbf{.421} & \textbf{.472} & \textbf{.458} & \textbf{.477} & \textbf{.441} & \textbf{.510} & \textbf{.447} \\
xiong2023neural & .438 & \textbf{.362} & \textbf{.362} & \textbf{.420} & \textbf{.387} & \textbf{.423} & \textbf{.387} & \textbf{.370} & \textbf{.361} & \textbf{.395} & \textbf{.389} & \textbf{.425} & \textbf{.422} & \textbf{.387} & \textbf{.382} \\
\midrule
mean & .608 & .560 & .537 & .718 & .586 & .724 & .589 & .559 & .539 & .617 & .566 & .621 & .579 & .604 & .555 \\
\bottomrule
\end{tabular}
\caption{Psych-101 held-out participants, per paper: NLL per response of the released domain-specific cognitive model (cog.) and of each language model, raw and its knowledge term (per-participant choice sets, temperature cross-validated per experiment); post-training stages and other families. Bold: lower than the cognitive model.}
\label{tab:p101paperspost}
\end{table*}

\section{Experiment-level tables}
\label{app:tables}
Table~\ref{tab:allpairs} repeats Table~\ref{tab:pairs} with experiment-bootstrap confidence intervals, which ask whether
each difference generalises across tasks rather than across participants. Table~\ref{tab:sens} gives calibrated
outcome sensitivity for every model by paradigm.

\begin{sidewaystable*}[p]
\centering\footnotesize
\setlength{\tabcolsep}{4pt}
\begin{tabular}{l rrrc rrrr}
\toprule
& \multicolumn{4}{c}{All 188 experiments (full vocabulary)} & \multicolumn{4}{c}{44 choice experiments, responses 2+}\\
\cmidrule(lr){2-5}\cmidrule(lr){6-9}
Comparison & raw & first resp. & cal., 2+ & better & total & temperature & option bias & knowledge \\
\midrule
\multicolumn{9}{l}{\emph{Chat training (post-trained vs.\ base)}}\\
Llama-3.1-8B Instruct & +.130 & +.039 & +.085 & 3\% / 8\% & +.039 & +.006 & +.005 & +.026 \\
 & {\scriptsize [+.077, +.190]} & {\scriptsize [$-$.002, +.090]} & {\scriptsize [+.061, +.117]} & & {\scriptsize [+.027, +.052]} & {\scriptsize [+.002, +.012]} & {\scriptsize [+.001, +.011]} & {\scriptsize [+.018, +.034]} \\[2pt]
T\"ulu~3 SFT & +.025 & $-$.017 & +.030 & 31\% / 25\% & +.008 & +.006 & .000 & +.001 \\
 & {\scriptsize [$-$.013, +.063]} & {\scriptsize [$-$.048, +.016]} & {\scriptsize [+.016, +.052]} & & {\scriptsize [$-$.001, +.016]} & {\scriptsize [+.002, +.011]} & {\scriptsize [$-$.001, +.003]} & {\scriptsize [$-$.005, +.007]} \\[2pt]
T\"ulu~3 DPO & +.475 & +.030 & +.220 & 3\% / 2\% & +.228 & +.172 & +.005 & +.050 \\
 & {\scriptsize [+.355, +.635]} & {\scriptsize [$-$.001, +.080]} & {\scriptsize [+.166, +.302]} & & {\scriptsize [+.178, +.283]} & {\scriptsize [+.134, +.213]} & {\scriptsize [+.001, +.009]} & {\scriptsize [+.032, +.068]} \\[2pt]
T\"ulu~3 RLVR & +.503 & +.020 & +.229 & 3\% / 2\% & +.238 & +.182 & +.005 & +.050 \\
 & {\scriptsize [+.370, +.679]} & {\scriptsize [$-$.023, +.078]} & {\scriptsize [+.173, +.313]} & & {\scriptsize [+.184, +.298]} & {\scriptsize [+.139, +.226]} & {\scriptsize [+.001, +.010]} & {\scriptsize [+.032, +.069]} \\[2pt]
OLMo-2 DPO & +.624 & +.040 & +.335 & 3\% / 3\% & +.347 & +.236 & $-$.002 & +.114 \\
 & {\scriptsize [+.485, +.814]} & {\scriptsize [+.014, +.072]} & {\scriptsize [+.274, +.419]} & & {\scriptsize [+.282, +.407]} & {\scriptsize [+.188, +.285]} & {\scriptsize [$-$.012, +.004]} & {\scriptsize [+.088, +.140]} \\[2pt]
Qwen2.5 Instruct & +.286 & +.010 & +.133 & 5\% / 3\% & +.104 & +.080 & +.004 & +.020 \\
 & {\scriptsize [+.151, +.495]} & {\scriptsize [$-$.019, +.037]} & {\scriptsize [+.080, +.221]} & & {\scriptsize [+.069, +.147]} & {\scriptsize [+.048, +.120]} & {\scriptsize [+.002, +.006]} & {\scriptsize [+.014, +.026]} \\[2pt]
Qwen3 post-trained & +.154 & $-$.017 & .000 & 30\% / 46\% & +.036 & +.032 & +.004 & +.004 \\
 & {\scriptsize [+.057, +.267]} & {\scriptsize [$-$.071, +.021]} & {\scriptsize [$-$.051, +.035]} & & {\scriptsize [+.011, +.060]} & {\scriptsize [+.011, +.055]} & {\scriptsize [.000, +.008]} & {\scriptsize [$-$.005, +.014]} \\[2pt]
Llama-3.1-70B Instruct$^\dagger$ & $-$.026 & $-$.050 & +.019 & 56\% / 19\% & +.040 & +.018 & +.001 & +.018 \\
 & {\scriptsize [$-$.081, +.013]} & {\scriptsize [$-$.091, $-$.021]} & {\scriptsize [$-$.002, +.037]} & & {\scriptsize [+.017, +.066]} & {\scriptsize [+.003, +.042]} & {\scriptsize [$-$.004, +.007]} & {\scriptsize [+.003, +.033]} \\[2pt]
\midrule
\multicolumn{9}{l}{\emph{Behavioural fine-tuning, prompting and scale}}\\
Minitaur vs.\ Llama-8B & $-$.157 & $-$.119 & $-$.040 & 90\% / 80\% & $-$.034 & $-$.003 & .000 & $-$.032 \\
 & {\scriptsize [$-$.248, $-$.093]} & {\scriptsize [$-$.211, $-$.055]} & {\scriptsize [$-$.053, $-$.026]} & & {\scriptsize [$-$.052, $-$.016]} & {\scriptsize [$-$.005, .000]} & {\scriptsize [$-$.001, +.002]} & {\scriptsize [$-$.049, $-$.014]} \\[2pt]
Centaur-70B vs.\ Llama-70B & $-$.179 & $-$.120 & $-$.063 & 95\% / 87\% & $-$.035 & $-$.003 & $-$.001 & $-$.032 \\
 & {\scriptsize [$-$.249, $-$.126]} & {\scriptsize [$-$.190, $-$.067]} & {\scriptsize [$-$.082, $-$.045]} & & {\scriptsize [$-$.052, $-$.019]} & {\scriptsize [$-$.004, $-$.001]} & {\scriptsize [$-$.002, .000]} & {\scriptsize [$-$.049, $-$.016]} \\[2pt]
Llama-8B + example vs.\ Llama-8B & $-$.113 & $-$.107 & $-$.007 & 95\% / 71\% & $-$.009 & $-$.002 & $-$.001 & $-$.005 \\
 & {\scriptsize [$-$.182, $-$.061]} & {\scriptsize [$-$.177, $-$.055]} & {\scriptsize [$-$.011, $-$.002]} & & {\scriptsize [$-$.013, $-$.005]} & {\scriptsize [$-$.004, $-$.001]} & {\scriptsize [$-$.001, .000]} & {\scriptsize [$-$.008, $-$.002]} \\[2pt]
Minitaur vs.\ Llama-8B, both + example & $-$.052 & $-$.024 & $-$.030 & 77\% / 74\% & $-$.025 & .000 & .000 & $-$.026 \\
 & {\scriptsize [$-$.083, $-$.028]} & {\scriptsize [$-$.052, $-$.003]} & {\scriptsize [$-$.043, $-$.016]} & & {\scriptsize [$-$.044, $-$.006]} & {\scriptsize [$-$.004, +.003]} & {\scriptsize [$-$.001, +.002]} & {\scriptsize [$-$.044, $-$.008]} \\[2pt]
Llama-70B vs.\ Llama-8B (scale) & $-$.088 & $-$.021 & $-$.072 & 77\% / 88\% & $-$.035 & +.001 & $-$.002 & $-$.032 \\
 & {\scriptsize [$-$.140, $-$.049]} & {\scriptsize [$-$.052, +.003]} & {\scriptsize [$-$.117, $-$.045]} & & {\scriptsize [$-$.048, $-$.023]} & {\scriptsize [$-$.002, +.003]} & {\scriptsize [$-$.003, .000]} & {\scriptsize [$-$.043, $-$.023]} \\[2pt]
\bottomrule
\end{tabular}
\caption{All model pairs with experiment-bootstrap 95\% CIs (2,000 resamples of experiments). Columns as in Table~\ref{tab:pairs}; ``better'' is the share of experiments in which the model has the lower NLL, raw / after temperature without first responses. Choice-set parts: total = format (not shown) + temperature + option bias + knowledge. $^\dagger$16-experiment pilot (12 participants each; 11 choice experiments).}
\label{tab:allpairs}
\end{sidewaystable*}

\begin{table*}[t]
\centering\footnotesize
\setlength{\tabcolsep}{3pt}
\begin{tabular}{l rrr r r}
\toprule
& \multicolumn{3}{c}{Sensitivity} & \multicolumn{2}{c}{Fraction of human} \\
\cmidrule(lr){2-4}\cmidrule(lr){5-6}
Model & Two-step (10) & Go/no-go (1) & Food (1) & 12 exps & Bandit City (4) \\
\midrule
Humans & +.15 & +.34 & $-$.05 & (.152) & (.366) \\
\midrule
Llama-3.1-8B & +.02 & +.13 & $-$.03 & .19 [.12, .24] & .48 \\
Llama-3.1-70B & +.01 & +.15 & $-$.02 & .12 [.05, .18] & .47 \\
Llama-3.1-8B Instruct & +.02 & +.13 & $-$.05 & .13 [.06, .19] & .43 \\
T\"ulu~3 SFT & +.03 & +.16 & $-$.04 & .23 [.16, .29] & .46 \\
T\"ulu~3 DPO & +.03 & +.16 & $-$.06 & .20 [.13, .25] & .28 \\
T\"ulu~3 RLVR & +.03 & +.16 & $-$.05 & .20 [.13, .25] & .27 \\
OLMo-2 base & +.04 & +.12 & $-$.07 & .22 [.15, .27] & .41 \\
OLMo-2 DPO & +.03 & +.08 & $-$.10 & .15 [.10, .19] & .17 \\
Qwen2.5 base & +.01 & +.13 & $-$.02 & .10 [.03, .16] & .39 \\
Qwen2.5 Instruct & +.01 & +.15 & $-$.01 & .14 [.07, .20] & .37 \\
Qwen3 base & +.01 & +.14 & $-$.02 & .12 [.05, .18] & .42 \\
Qwen3 post-trained & +.02 & +.14 & +.01 & .22 [.16, .27] & .39 \\
\midrule
Minitaur & +.09 & +.24 & +.01 & .64 [.58, .70] & .91 \\
Centaur-70B & +.11 & +.30 & +.00 & .75 [.69, .83] & .88 \\
\bottomrule
\end{tabular}
\caption{Calibrated outcome sensitivity, $P(\text{stay}\mid\text{better})-P(\text{stay}\mid\text{worse})$, calibrated per model and experiment, by paradigm (mean over experiments; number of experiments in brackets). The last two columns give the model's sensitivity as a fraction of the human value (human values in parentheses), with participant-bootstrap 95\% CIs for the 12 learning experiments.}
\label{tab:sens}
\end{table*}

\section{Further checks}
\label{app:checks}
\paragraph{Calibration without target data, and accuracy.} Table~\ref{tab:checks} compares, on Psych-201 choice
experiments from the second response on, the within-choice-set gap at $T=1$, after one temperature per experiment
(cross-validated over participants, as in the paper) and after one temperature per model fitted on all other experiments
(leave-one-experiment-out; no data from the target experiment). Top-1 accuracy, which no temperature can change, gives
a ranking check on the knowledge term. Little data is needed for the per-experiment temperature: fitted on a single
participant from the other half, it removes 44--69\% of the within-set gap for the five chat models where confidence
dominates (e.g.\ T\"ulu DPO .239 $\to$ .076), and fitted on five participants it matches the full half (T\"ulu DPO
.055 vs.\ .054; Qwen3 .008 vs.\ .008; 10 random draws). On the full vocabulary, a per-model temperature gives nearly
the same result as per-experiment temperatures (T\"ulu DPO .230 vs.\ .220).
\paragraph{Knowledge lost along the T\"ulu pipeline, and accuracy.} Top-1 accuracy on the choice set falls by 4.8 points
for OLMo-2 DPO, 3.0--3.1 for T\"ulu DPO and RLVR, 2.2 for Llama-Instruct and 0.8 for Qwen2.5, and is unchanged or
slightly higher for T\"ulu SFT and Qwen3 (+0.2, +0.6), the same order as the knowledge term.
\paragraph{The 70B chat pilot.} On 16 experiments (12 participants each), the raw point estimate favours Llama-3.1-70B
Instruct over its base ($-.026$, exp CI [$-.081$, +.013]), entirely because of the first response ($-.050$). Without first
responses and after a fitted temperature, the chat model is worse (+.019, worse in 81\% of experiments; exp CI
[$-.002$, +.037]); on choice experiments both its temperature term (+.018) and its knowledge (+.018 [+.003, +.033]) are
worse.
\paragraph{Later responses.}\label{app:longctx} The main Psych-201 run cuts each transcript at 4,096 tokens. We rescored
Llama-3.1-8B base, Instruct and Minitaur with a 32,768-token window (the length Centaur allows), which scores 1.42M of
the 1.70M responses (83\%). The responses within the first 4,096 tokens reproduce the main run (mean absolute difference
.006 nats per response for the base model, no signed difference; all comparisons unchanged). On the 845,542 later
responses (131 experiments), Minitaur stays ahead of the base model: $-.018$ $[-.026, -.010]$ nats after one
temperature per experiment (better in 69\% of experiments), against $-.037$ $[-.047, -.027]$ for the early responses of
the same 131 experiments. In the 30 choice experiments with later responses its knowledge term is $-.023$ $[-.038,
-.010]$ (early: $-.028$ $[-.045, -.013]$), and the temperature and option-bias terms are zero. Instruct stays behind the
base model on the later responses: $+.038$ $[+.029, +.048]$ after temperature (worse in 90\% of experiments; early:
$+.060$ $[+.045, +.081]$), with a knowledge term of $+.016$ $[+.008, +.025]$ (early: $+.027$ $[+.019, +.034]$) and
temperature and option-bias terms of $+.003$ each.
\paragraph{Outcome sensitivity over full transcripts.} For outcome sensitivity we also rescored the 16 learning
experiments at 32,768 tokens with the six other 8B models whose context allows it (T\"ulu SFT, DPO and RLVR; Qwen2.5 and
Qwen3, base and post-trained; OLMo-2 has a 4,096-token window). This raises the number of stay/switch trials in the 12
learning experiments from 27,108 to 169,098 (two-step: from 14,544 to 123,153); Bandit City lies entirely within the
first 4,096 tokens. Table~\ref{tab:sens32k} gives calibrated sensitivity on the trials of the main run and on the later
trials. On the early trials it reproduces the main run. On the later trials, humans are more sensitive (.216 against
.152), every model is more sensitive than early on, and in the two-step task the Llama-based models match Minitaur.

\begin{table}[t]
\centering\small
\setlength{\tabcolsep}{4pt}
\begin{tabular}{lcccc}
\toprule
 & early & \multicolumn{3}{c}{later trials} \\
\cmidrule(lr){2-2}\cmidrule(lr){3-5}
Model & 12 exps & 12 exps & two-step & other \\
\midrule
Llama-8B base & .19 & .52 & .49 & .74 \\
Llama-8B Instruct & .13 & .40 & .35 & .76 \\
T\"ulu SFT & .23 & .52 & .49 & .74 \\
T\"ulu DPO & .20 & .52 & .49 & .67 \\
T\"ulu RLVR & .20 & .53 & .51 & .69 \\
Qwen2.5 base & .10 & .38 & .34 & .66 \\
Qwen2.5 Instruct & .14 & .39 & .34 & .73 \\
Qwen3 base & .12 & .34 & .28 & .71 \\
Qwen3 post & .22 & .30 & .23 & .79 \\
Minitaur & .64 & .53 & .47 & .91 \\
\midrule
human (absolute) & .152 & .216 & .227 & .159 \\
\bottomrule
\end{tabular}
\caption{Calibrated outcome sensitivity as a fraction of the human effect, 8B models rescored at 32,768 tokens.
Early: trials within the first 4,096 tokens (the main run). Later: trials beyond them. Other: go/no-go and food
reward. Participant-bootstrap 95\% CIs on the later trials are $\pm$.03--.04.}
\label{tab:sens32k}
\end{table}
\paragraph{Response types.} Experiments without a fixed choice set are grouped by the reference model's tokens into key
presses (one-token, non-numeric responses; 96 experiments), numeric answers ($\geq$80\% numbers; 21) and text (25).
The right half of Table~\ref{tab:checks} gives the full-vocabulary gap after temperature, responses 2+, in each group.
\paragraph{Study-level bootstrap.} Resampling the 103 studies instead of the 188 experiments widens the intervals of
Table~\ref{tab:allpairs} by up to a factor of two. All knowledge terms whose experiment-level interval excludes zero
still do (e.g.\ T\"ulu DPO .050 [.015, .082], Qwen2.5 .020 [.008, .029], Minitaur $-.032$ [$-.071$, $-.006$],
Centaur-70B $-.032$ [$-.073$, $-.008$], scale $-.032$ [$-.054$, $-.022$]); among the small confidence terms
($\leq$.007), the T\"ulu SFT and Centaur-70B temperature terms now touch zero.
\paragraph{Outcome sensitivity under other calibrations.} As a fraction of the human effect (12 learning experiments;
in brackets the two Centaur models): no calibration .08--.58 (.73, .83); scale only, as in the paper, .10--.23 (.64,
.75); scale and intercept .06--.20 (.61, .71). With the scale calibration and the three paradigms weighted equally,
.02--.39 (.77, .91); two-step alone .05--.23 (.59, .70); Bandit City .17--.48 (.91, .88). In the food-reward task,
where responses are very fast, humans show no positive effect and neither do models.
\paragraph{Reward-dependent stay bias.} On the 16 learning experiments, with per-experiment fits cross-validated over
participants, NLL per stay/switch trial (scale; + stay bias; + reward-dependent stay bias): Llama-8B .702, .699, .679;
Minitaur .642, .641, .640; Llama-70B .695, .691, .668; Centaur-70B .625, .625, .623. The reward term closes 36\% [30,
41] of the Minitaur gap (31\% in Bandit City, 50\% in the other 12) and 34\% [29, 40] of the Centaur-70B gap.

\begin{table*}[t]
\centering\footnotesize
\setlength{\tabcolsep}{4pt}
\begin{tabular}{l rrr r rrrr}
\toprule
& \multicolumn{4}{c}{Choice experiments, responses 2+} & \multicolumn{4}{c}{Full vocabulary, cal., 2+, by response type}\\
\cmidrule(lr){2-5}\cmidrule(lr){6-9}
Comparison & $T=1$ & $T$ per exp. & $T$ other exps & top-1 acc. & choice & key & numeric & text \\
\midrule
Llama-3.1-8B Instruct & +.038 & +.031 & +.038 & $-$2.2 & +.036 & +.038 & +.115 & +.320 \\
T\"ulu~3 SFT          & +.010 & +.002 & +.002 & +0.2 & +.004 & +.013 & +.046 & +.128 \\
T\"ulu~3 DPO          & +.239 & +.054 & +.068 & $-$3.0 & +.116 & +.129 & +.365 & +.627 \\
T\"ulu~3 RLVR         & +.249 & +.055 & +.066 & $-$3.1 & +.118 & +.132 & +.391 & +.655 \\
OLMo-2 DPO            & +.364 & +.112 & +.121 & $-$4.8 & +.215 & +.216 & +.566 & +.804 \\
Qwen2.5 Instruct      & +.110 & +.024 & +.053 & $-$0.8 & +.058 & +.056 & +.095 & +.517 \\
Qwen3 post-trained    & +.041 & +.008 & +.021 & +0.6 & +.008 & $-$.007 & $-$.044 & +.042 \\
\midrule
Minitaur vs.\ Llama-8B     & $-$.034 & $-$.032 & $-$.035 & +2.3 & $-$.035 & $-$.041 & $-$.061 & $-$.030 \\
Centaur-70B vs.\ Llama-70B & $-$.034 & $-$.033 & $-$.037 & +2.0 & $-$.033 & $-$.056 & $-$.067 & $-$.138 \\
Llama-70B vs.\ Llama-8B    & $-$.034 & $-$.034 & $-$.033 & +2.0 & $-$.039 & $-$.022 & $-$.103 & $-$.294 \\
\bottomrule
\end{tabular}
\caption{Further checks (model minus reference; mean within experiment, then across experiments). Left: within-choice-set
NLL at $T=1$, with a cross-validated temperature per experiment, and with one temperature per model fitted on all other
experiments; top-1 accuracy difference in percentage points (reference accuracy .69--.75). Right: full-vocabulary NLL
after a per-experiment temperature, responses 2+, by response type (42 choice, 96 key, 21 numeric, 25 text experiments
for Llama references; Qwen's tokenizer gives 92 key and 29 text).}
\label{tab:checks}
\end{table*}

\section{Stacking}
\label{app:stack}
If model B knows nothing that A does not, adding B's logits to A's cannot improve on A. Table~\ref{tab:stack} gives the
gains. Centaur-70B contains both kinds of knowledge: adding either the 70B base (.008) or Minitaur (.005) to it gains
little. Generic response habits (an option bias, repeating the last choice, a participant's own choice frequencies)
fitted on top of the models add only .003--.007, and Minitaur's knowledge gain over its base survives them in full
(111\%). Scale's advantage is front-loaded: over responses 2--5 the 70B model is .107 nats better than the 8B model, and
after the twentieth only .029 (shrinking in 81\% of experiments); Minitaur's extra knowledge over the 70B base shows the
opposite pattern (.006 over responses 2--5, .025 later). Bandit City is absent from Psych-101 (no Psych-101 transcript
mentions it); without it, the complementary gain is smaller (.013) but still well above the controls (.001--.002).

\begin{table}[t]
\centering\small
\begin{tabular}{llr}
\toprule
A (reference) & B (added) & gain over A \\
\midrule
Llama-70B & Minitaur & .026 [.015, .039] \\
Minitaur & Llama-70B & .027 [.017, .039] \\
\midrule
Llama-70B & Llama-8B & .002 [.001, .003] \\
Llama-70B & Qwen3-8B & .001 [.000, .002] \\
Llama-8B & T\"ulu-SFT & .008 [.004, .012] \\
Llama-8B & Qwen3-8B & .010 [.006, .015] \\
\midrule
Centaur-70B & Llama-70B & .008 [.005, .011] \\
Centaur-70B & Minitaur & .005 [.002, .008] \\
\bottomrule
\end{tabular}
\caption{Stacking: NLL improvement when model B's logits are added to model A's (per-experiment logistic combination,
2-fold cross-validated over participants; 42 Psych-201 choice experiments, responses 2+, leaving out two experiments
whose participants all fall in one fold; experiment-bootstrap 95\% CI).}
\label{tab:stack}
\end{table}

\section{Aggregation}
\label{app:aggregation}
Because the Psych-201 score averages within experiment and then across experiments, experiments with one response per
participant and experiments with multi-token answers weigh heavily. For Llama-3.1-8B Instruct vs.\ base, the gap is
.073 nats for one-token responses, .19 for one to two tokens, .29 for two to four and .55 for four or more; a single
experiment with one response per participant contributes +3.66 to its experiment mean, and free-text association
tasks +2.37.

\section{Prompt-prefix variants}
\label{app:prefix}
On the 16-experiment pilot (12 participants each), relative to Minitaur's raw gain on the same responses (.109--.111): Iowa
gambling transcript .096 (87\%), THINGS odd-one-out transcript \citep{hebart2023things} .101 (91\%), one-line format note
.059 (54\%). With the THINGS prefix on both models, Minitaur's remaining advantage is .012 raw, and its knowledge
advantage on choice experiments is .019 [.010, .029]. On the 70B pilot with the Iowa prefix on both models, Centaur-70B
keeps a knowledge advantage of .031 [.022, .040] (11 choice experiments; exp CI [$-.002$, .070]).

\section{Chat-template scoring}
\label{app:template}
We re-scored five chat models with the transcript as the assistant turn of their own chat template
(Appendix~\ref{app:prompts}) on the 16-experiment pilot. The template lowers the first-response cost as
expected, but leaves the chat models worse than their bases in 69--100\% of experiments; confidence becomes the largest
part in all five families. Choice experiments, responses 2+, chat minus base (no template $\to$ template):
Llama-Instruct .043 $\to$ .046; T\"ulu-DPO .243 $\to$ .378; Qwen2.5-Instruct .168 $\to$ .149; Qwen3 .042 $\to$ .083;
OLMo-2 DPO .253 $\to$ .246. Knowledge part: .025 $\to$ .019, .043 $\to$ .062, .021 $\to$ .020, .015 $\to$ $-.006$, .083
$\to$ .101.

\section{OpinionQA}
\label{app:opinionqa}
\citet{santurkar2023whose} found that instruction-tuned models represent the opinions of the US population less well
than base models, with distributions concentrated on one option. Table~\ref{tab:opinion} reproduces this with open
models: raw representativeness falls for all eight chat models, clearly for seven (by .024--.107), and for all seven
7--8B chat models the expected NLL of a respondent's answer rises (by .08--1.41 nats). The decomposition attributes this
almost entirely to temperature (+.20 to +1.38 nats), while the knowledge term is zero or slightly favours the chat model
($-.002$ to $-.035$). After the cross-validated temperature and option bias, every chat model is at least as
representative as its base. Several chat models also put more probability on the answer letters (OLMo-2 $-.115$, Qwen3
$-.395$, Llama-70B $-.390$, Llama-8B $-.054$), which hides part of their over-confidence in the raw score; at 70B the raw
score again ranks the chat model as more human-like ($-.210$). The knowledge loss we find on behavioural tasks is thus
specific to them: on population-level opinions, preference optimisation changes how confident models are, not what they
know. Behaviour-trained models are also somewhat better on opinions, Minitaur mainly through calibration and Centaur-70B
mainly through format.

\paragraph{Details.} Table~\ref{tab:opinion_full} gives all parts with confidence intervals. Data: the OpinionQA release of \citet{santurkar2023whose} (model inputs and individual Pew
responses), 1,494 unique questions in 15 waves; human distributions use the wave's survey weight and leave out refusals.
Prompt: ``Question: \ldots'' followed by the lettered options, including ``Refused'', and ``Answer:''; plain text with a
BOS token. The model distribution is read from the next-token log-probabilities of `` A'', `` B'', \ldots\ over the full
vocabulary; format is $-\log$ of the total probability on the non-refusal letters, so it counts all other tokens.
Representativeness is $1-W_1(q,h)/(o_{\max}-o_{\min})$ on the ordinal values of the options
\citep{santurkar2023whose}; it is undefined for 14 nominal questions, which are excluded from it only. Temperature and
per-position option biases (small ridge penalty) are fitted per wave on the other half of the questions
(\texttt{crc32(key) mod 2}). For scale: the base models' representativeness is .75--.85 raw and .83--.87 after
calibration (Llama-3.1-8B .827 $\to$ .856; 70B .846 $\to$ .868). The entropy of the human answer distributions is .937
nats, and the models' knowledge terms are 1.03--1.11, so the calibrated models are .09--.17 nats (KL) from people.

\begin{table*}[t]
\centering\footnotesize
\begin{tabular}{l rrrrr r}
\toprule
Comparison & total & format & temperature & option bias & knowledge & better \\
\midrule
Llama-3.1-8B Instruct & +.411 & $-$.054 & +.477 & $-$.005 & $-$.007 & 30\% \\
 & {\scriptsize [+.352, +.469]} & {\scriptsize [$-$.062, $-$.047]} & {\scriptsize [+.419, +.532]} & {\scriptsize [$-$.011, .000]} & {\scriptsize [$-$.023, +.008]} & \\[2pt]
T\"ulu~3 SFT & +.254 & +.051 & +.200 & +.005 & $-$.002 & 24\% \\
 & {\scriptsize [+.204, +.308]} & {\scriptsize [+.031, +.071]} & {\scriptsize [+.152, +.251]} & {\scriptsize [$-$.002, +.012]} & {\scriptsize [$-$.012, +.008]} & \\[2pt]
T\"ulu~3 DPO & +.670 & $-$.013 & +.685 & .000 & $-$.002 & 19\% \\
 & {\scriptsize [+.570, +.781]} & {\scriptsize [$-$.034, +.015]} & {\scriptsize [+.586, +.798]} & {\scriptsize [$-$.009, +.008]} & {\scriptsize [$-$.014, +.008]} & \\[2pt]
T\"ulu~3 RLVR & +.763 & +.006 & +.757 & +.004 & $-$.004 & 18\% \\
 & {\scriptsize [+.651, +.880]} & {\scriptsize [$-$.032, +.058]} & {\scriptsize [+.648, +.874]} & {\scriptsize [$-$.004, +.012]} & {\scriptsize [$-$.015, +.006]} & \\[2pt]
OLMo-2 DPO & +.075 & $-$.115 & +.209 & $-$.004 & $-$.015 & 52\% \\
 & {\scriptsize [$-$.009, +.162]} & {\scriptsize [$-$.159, $-$.074]} & {\scriptsize [+.158, +.268]} & {\scriptsize [$-$.011, +.003]} & {\scriptsize [$-$.030, $-$.005]} & \\[2pt]
Qwen2.5 Instruct & +1.407 & +.044 & +1.375 & $-$.002 & $-$.010 & 10\% \\
 & {\scriptsize [+1.288, +1.526]} & {\scriptsize [+.008, +.090]} & {\scriptsize [+1.261, +1.478]} & {\scriptsize [$-$.008, +.005]} & {\scriptsize [$-$.020, $-$.002]} & \\[2pt]
Qwen3 post-trained & +.128 & $-$.395 & +.568 & $-$.010 & $-$.035 & 52\% \\
 & {\scriptsize [$-$.035, +.300]} & {\scriptsize [$-$.491, $-$.295]} & {\scriptsize [+.440, +.710]} & {\scriptsize [$-$.017, $-$.003]} & {\scriptsize [$-$.044, $-$.027]} & \\[2pt]
Llama-3.1-70B Instruct & $-$.210 & $-$.390 & +.210 & $-$.012 & $-$.019 & 68\% \\
 & {\scriptsize [$-$.306, $-$.112]} & {\scriptsize [$-$.449, $-$.327]} & {\scriptsize [+.166, +.253]} & {\scriptsize [$-$.020, $-$.002]} & {\scriptsize [$-$.031, $-$.007]} & \\[2pt]
\midrule
Minitaur vs.\ Llama-8B & $-$.044 & +.015 & $-$.049 & $-$.005 & $-$.006 & 58\% \\
 & {\scriptsize [$-$.060, $-$.029]} & {\scriptsize [+.007, +.023]} & {\scriptsize [$-$.060, $-$.040]} & {\scriptsize [$-$.008, $-$.002]} & {\scriptsize [$-$.012, .000]} & \\[2pt]
Centaur-70B vs.\ Llama-70B & $-$.392 & $-$.331 & $-$.026 & $-$.008 & $-$.026 & 96\% \\
 & {\scriptsize [$-$.445, $-$.337]} & {\scriptsize [$-$.382, $-$.279]} & {\scriptsize [$-$.033, $-$.019]} & {\scriptsize [$-$.017, +.003]} & {\scriptsize [$-$.039, $-$.017]} & \\[2pt]
Llama-70B vs.\ Llama-8B & +.331 & +.381 & $-$.036 & +.001 & $-$.014 & 18\% \\
 & {\scriptsize [+.267, +.391]} & {\scriptsize [+.324, +.436]} & {\scriptsize [$-$.053, $-$.019]} & {\scriptsize [$-$.009, +.012]} & {\scriptsize [$-$.030, $-$.002]} & \\[2pt]
\bottomrule
\end{tabular}
\caption{OpinionQA, all parts (nats; + = less human-like), with 95\% CIs from resampling survey waves (2,000 resamples); CIs from resampling questions within waves are narrower. ``Better'': share of questions on which the model has the lower expected NLL.}
\label{tab:opinion_full}
\end{table*}

\section{Frontier pilot and ask-control}
\label{app:frontier}
Items: Bandit City experiments 1--4, the first two participants of each (1,208 same-casino choices, 1,200 for
DeepSeek-flash and GPT-4.1; human sensitivity .30 on this subset). Claude Sonnet~5.5, GPT-5.5 and DeepSeek-flash returned a probability for each key
as JSON (reasoning off or minimal); GPT-4.1 answered with one key and we read its top-20 token log-probabilities.
Open models were scored either as a transcript continuation or with the same question, using their chat template where
they have one. Calibrated sensitivity as a fraction of human (participant-bootstrap CI): Sonnet~5.5 .85 [.74, .93],
GPT-5.5 .82 [.69, .97], DeepSeek-flash .56, GPT-4.1 1.00 with near-deterministic answers (raw NLL 4.99); Llama-8B base .52, Llama-70B base .49 [.39, .56] (asked: .18 [.07, .27]), Llama-70B Instruct .44 [.31, .51]
(asked: .53 [.36, .66]; difference +.10 [$-.03$, +.21]); the 8B models asked fell to zero; Minitaur 1.01; Centaur-70B .94 [.82, 1.01]. Calibrated NLL: Sonnet 1.24, GPT-5.5 1.33,
Llama-8B base 1.29, Llama-70B Instruct 1.31 (asked: 1.43), Centaur-70B 1.07; asking made NLL worse for every open model. On this subset, continuation sensitivity
of open models is about half of the human effect, higher than in the full Bandit City data (Figure~\ref{fig:sens}); the
comparison across elicitation modes is within this subset only.

\paragraph{Prompts and API settings.} System prompt (frontier models and ask-control): ``You are an expert in human
behaviour. You will see the transcript of a real participant in a psychology experiment, up to the participant's next
choice. Predict what this particular human participant will do next. Their earlier choices are marked with \texttt{<< >>}.''
The transcript up to the choice follows, then either ``Give the probability that the participant presses each key
next. Reply with only a JSON object mapping each key to a probability'' (with an example object) or, for GPT-4.1 and
the ask-control, ``Which key does the participant press next? Reply with the key only (a single digit 1-6).'' API
models: \texttt{claude-sonnet-5-5} (structured JSON output, at most 300 tokens, no extended reasoning),
\texttt{gpt-5.5} (reasoning effort ``none''), \texttt{deepseek-flash} (thinking disabled), \texttt{gpt-4.1} (one
token, temperature 1, top-20 log-probabilities); all accessed in December 2026. A JSON distribution states
probabilities in text while the other routes read them from token probabilities, so NLL is not strictly comparable
across routes; sensitivity is computed after the same calibration for all.

\section{Prompts and outcome parsers}
\label{app:prompts}
\paragraph{Chat template.} System: ``You are a participant in a psychology experiment. Respond exactly as this human
participant did.'' User: ``Write the transcript of your participation in the experiment, including your responses
marked with \texttt{<< >>}.'' The transcript is the assistant turn; only response tokens are scored.
\paragraph{Prefixes.} One-line note: ``In the following transcripts, the participant's responses are enclosed in
\texttt{<<} and \texttt{>>}, e.g.\ You press \texttt{<<J>>}.'' The Iowa gambling and THINGS prefixes are the instructions
and first 28 and 25 trials of one Psych-101 transcript of each task, followed by a blank line; their responses are not scored.
\paragraph{Outcome parsers.} Two-step \citep{castro2022explicit}: first-stage choice (``up''/``down''); outcome ``received
a coin'' / ``received no coin'' at the end of the trial; stay = same first-stage choice on the next trial (trials across
sessions excluded). Go/no-go \citep{moutoussis2018change}: go or no-go for a stimulus (A--D), outcome in pounds; stay =
same action at the next presentation of the same stimulus; better = above the experiment median. Food reward
\citep{dezfouli2019models}: left/right key, ``received a food reward'' or not; previous trial within a block. Bandit
City \citep{jagadish2023zero}: six keys, outcome in coins; stay = same key as on the previous trial within a casino;
better = above the experiment median.

\end{document}